\documentclass[letterpaper]{article} 
\usepackage{aaai2027}
\usepackage[hyphens]{url}  
\usepackage{graphicx} 
\usepackage{natbib}  
\usepackage{caption} 
\usepackage{booktabs}

\usepackage{times}
\usepackage{soul}
\usepackage{url}
\usepackage{amsmath,amssymb,mathtools}
\usepackage{algorithm}

\usepackage[capitalize,noabbrev]{cleveref}
\usepackage{bm}
\usepackage[noend]{algpseudocode}
\usepackage{multirow}
\usepackage{color}
\usepackage{xcolor}
\usepackage[table]{xcolor}
\usepackage{tikz}
\usepackage{pifont}
\usepackage{pgfplots}
\pgfplotsset{compat=1.18}
\usepackage{eqparbox}
 \usepackage{siunitx}
 \usepgfplotslibrary{polar}
\usepackage{subcaption}
\usepackage{xspace}
\usepackage{cleveref}
\usepackage{tabularx}
\usepackage{array}

\DeclareRobustCommand{\ncmark}{{\normalfont\checkmark}}
\newcommand{\ncmiss}{\phantom{\ncmark}}
\DeclareRobustCommand{\nxmark}{\ensuremath{\times}}

\newcolumntype{L}[1]{>{\raggedright\arraybackslash}m{#1}}
\newcolumntype{C}[1]{>{\centering\arraybackslash}m{#1}}

\newcommand{\RowThree}[4]{
  \textsf{#1} &
  \includegraphics[width=\linewidth,height=2.5cm]{#2} &
  \includegraphics[width=\linewidth,height=2.5cm]{#3} &
  \includegraphics[width=\linewidth,height=2.5cm]{#4} \\
}

\makeatletter
\DeclareRobustCommand\onedot{\futurelet\@let@token\@onedot}
\def\@onedot{\ifx\@let@token.\else.\null\fi\xspace}

\def\eg{\emph{e.g}\onedot}

\makeatother

\newcolumntype{Y}{>{\raggedright\arraybackslash}X}

\newif\ifrevmarkup
\revmarkuptrue

\title{Exposure-Conditioned Depth-Free Space-Variant Defocus Augmentation for Single Domain-Generalized Detection}
\author{
    Linh Trinh\corresponding,
    Siegfried Mercelis,
    Ali Anwar
}
\affiliations{
    IDLab, Faculty of Applied Engineering, University of Antwerp - imec, Belgium\\
    {\tt\small\{linh.trinh, siegfried.mercelis, ali.anwar\}@uantwerpen.be}\\
}

\begin{document}

\maketitle

\begin{abstract}
Single-source domain generalization for object detection (S-DGOD) assumes only a single source domain available for training and therefore relies heavily on data augmentation to diversify the training distribution and generalize to unseen shifts. Existing methods effectively diversify source images by modifying individual appearance factors, but they generally treat these factors as independent post-processing effects. This can be limiting because visual variations in real images may be jointly determined by interacting camera processes rather than generated in isolation. In this study, we address this gap by proposing a forward imaging-based augmentation framework that generates source variations through coupled optical, sensor, and rendering stages. Specifically, we introduce depth-free space-variant defocus (DFSVD) to model spatially varying optical integration as exposure without requiring depth information. The resulting exposure is then passed to the exposure-conditioned sensor model that samples Poisson--Gaussian noise conditionally, followed by an ISP that maps the augmented signal back to image space. By varying acquisition conditions, the proposed framework produces capture-consistent augmentations that expand the effective source distribution. Extensive experiments on three common DGOD benchmarks show that our method consistently improves out-of-domain robustness, highlighting the sustainability of the augmentation paradigm for DGOD. 
\end{abstract}

\begin{links}
    \link{Code}{https://github.com/khaclinh/PCGSVD}
\end{links}

\section{Introduction}
\label{sec:intro}

Object detection is one of the fundamental tasks in computer vision and has recently seen significant technological breakthroughs \cite{survey_od}. Traditional object detection methods relied on the identically distributed hypothesis, which assumes that the training and testing datasets have identical data distributions \cite{fcos}. However, in real-world applications, object detection models are confronted by substantial challenges from domain shifts, and their performance often suffers significantly when deployed in unseen domains \cite{dg_survey}. To address these challenges, domain adaptation (DA) \cite{multi_source_free_da_neurip,multi_source_free_da_ijcv,multi_source_da_cvpr22,multi_source_da_wacv24,multi_source_da_iccv21,multi_source_da_cvpr22_2} and generalization (DG) \cite{single_dgod,diffusion_dgod,pdod,unbias_dgod,divalign,multi_dgod_cvpr23,multi_dgod_cvpr23_uav} methods for object detection have been investigated. In the context of DA methods, it is assumed that the target domain data is available during training. The primary limitation of this approach is the need of data collection and model re-training for various target domains, which is time consuming and constrains their practical applications.

DG, on the other hand, surpasses DA in its capabilities. The goal of this research line is to enable models trained on existing source domains to perform effectively on unseen domains \cite{dg_survey}. 
In object detection, the single-source DG setting (S-DGOD) has become widely studied, where the goal is to train a detector on one source domain while maintaining performance on unseen target domains \cite{single_dgod,diffusion_dgod,pdod,unbias_dgod,divalign}.
Within this setting, data augmentation is a particularly attractive approach because it expands the effective diversity of the single training domain without requiring additional data, modifications to the detector architecture, or auxiliary learning objectives \cite{physaug_dgod}.
Existing works typically expand training samples by composing pre-defined visual corruptions at the image level or on object regions \cite{oadg}. For example, DivAlign \cite{divalign} applies corruption-based transformations \cite{corruption} to diversify the source appearance. SRCD \cite{srcd} mixes global content with patch textures to encourage reliance on semantic cues. 
UFR \cite{unbias_dgod} augments object regions by jointly applying frequency-domain and spatial-domain transformations.
More recently, PhysAug \cite{physaug_dgod} targets illumination variation by post-processing RGB images with multiplicative global illumination masks constructed from predefined frequency components.

Although these approaches effectively diversify source images, they generally manipulate individual appearance factors at the rendered-image level, treating variations such as blur, noise, texture, color, and illumination as separate transformations. Such independent perturbations do not preserve the causal dependencies through which these variations arise during image acquisition. In a real camera, for example, optical integration redistributes incident radiance and determines the exposure received at each sensor pixel. This exposure subsequently governs the signal-dependent noise statistics of the sensor. Consequently, changes in sharpness and noise are physically coupled rather than independently generated.
This observation motivates us to construct augmentation through a forward imaging process instead of composing isolated post-processing transformations. Specifically, we jointly simulate spatially varying optical integration and sample sensor noise conditioned on the resulting exposure in the ISP domain, followed by variations in the rendering process. Each sampled imaging configuration therefore yields an augmented image through the coupled optical, sensor, and rendering stages of the camera pipeline. From a source image, this process generates multiple physically plausible realizations corresponding to different acquisition conditions, thereby expanding the effective source distribution along factors that commonly vary across cameras and imaging environments. Such structured diversification increases the likelihood that appearance shifts encountered in unseen domains are represented within the training distribution.

In summary, the main contributions of this work are:
\begin{itemize} 
    \item We propose a forward imaging-based augmentation framework for S-DGOD that jointly models optical integration, exposure-conditioned sensor noise, and image rendering to generate diverse, physically coherent realizations of camera acquisition. 
    \item Specifically, we introduce depth-free space-variant defocus (DFSVD) to model spatially varying optical integration without depth information, together with exposure-conditioned sensor model that samples noise conditioned on the resulting exposure, jointly producing capture-consistent augmentations.
    \item We evaluate our method on widely used S-DGOD benchmarks and provide thorough analyses of its effectiveness and limitations to guide its practical application.
\end{itemize}

\section{Related works}
\label{sec:rel_works}
\subsection{Single source domain generalized detection}
Existing S-DGOD methods can be broadly grouped into three categories. First, augmentation-only approaches increase the diversity of the single source data by applying hand-designed transformations, including frequency-based perturbations \cite{unbias_dgod}, object-level or multi-level compositional corruptions \cite{oadg}, corruption-based augmentation \cite{divalign}, and spectrum-based augmentation schemes \cite{multi_dgod_cvpr23_uav}. 
Second, augmentation combined with additional learning objectives improves generalization by explicitly shaping representations beyond standard detection losses, e.g., through distillation or auxiliary alignment objectives \cite{diffusion_dgod,single_dgod}, causal learning \cite{srcd}, or multi-view learning strategies \cite{multi_dgod_cvpr23}. 
Third, foundation-model-driven approaches leverage large pretrained models, such as language-vision models \cite{clip,pdod,vlm_dgod} or diffusion models \cite{diffusion_dgod,ddpm}, to generate augmented semantic feature or provide supervision via knowledge distillation. 
Among these approaches, augmentation-only methods are particularly attractive for S-DGOD because they expand the effective diversity of the single source domain without requiring additional data, modifications to the detector architecture, or auxiliary learning objectives.

\subsection{Data augmentation for domain generalization} 
Data augmentation is one of the most widely adopted strategies for DG \cite{dg_survey}. Existing methods mainly construct diverse training samples through image-level transformations. Specifically, Cutout \cite{cutout_aug} randomly masks image regions, PhotoDistort \cite{photo_distort} perturbs photometric properties, and AugMix \cite{augmix} mixes multiple augmentation chains. DivAlign \cite{divalign} applies a broad set of corruption operators \cite{corruption} to diversify the source domain, whereas PhysAug \cite{physaug_dgod} introduces frequency-based perturbations to simulate non-ideal imaging conditions. In contrast, detector-specific methods incorporate object information into augmentation. For example, OA-Mix \cite{oadg} combines multi-level transformations with object-aware mixing to increase domain diversity while preserving object semantics.
Unlike these methods, our approach jointly models coupled camera-acquisition processes to expand source-domain diversity through variations arising from their interactions. The following section presents the proposed framework in detail.

\section{Method}
\label{sec:method}
In this section, we first review the standard camera image-formation pipeline and then derive our augmentation framework by modifying its key stages.

\begin{figure*}[t]
    \centering
    \includegraphics[width=0.9\linewidth]{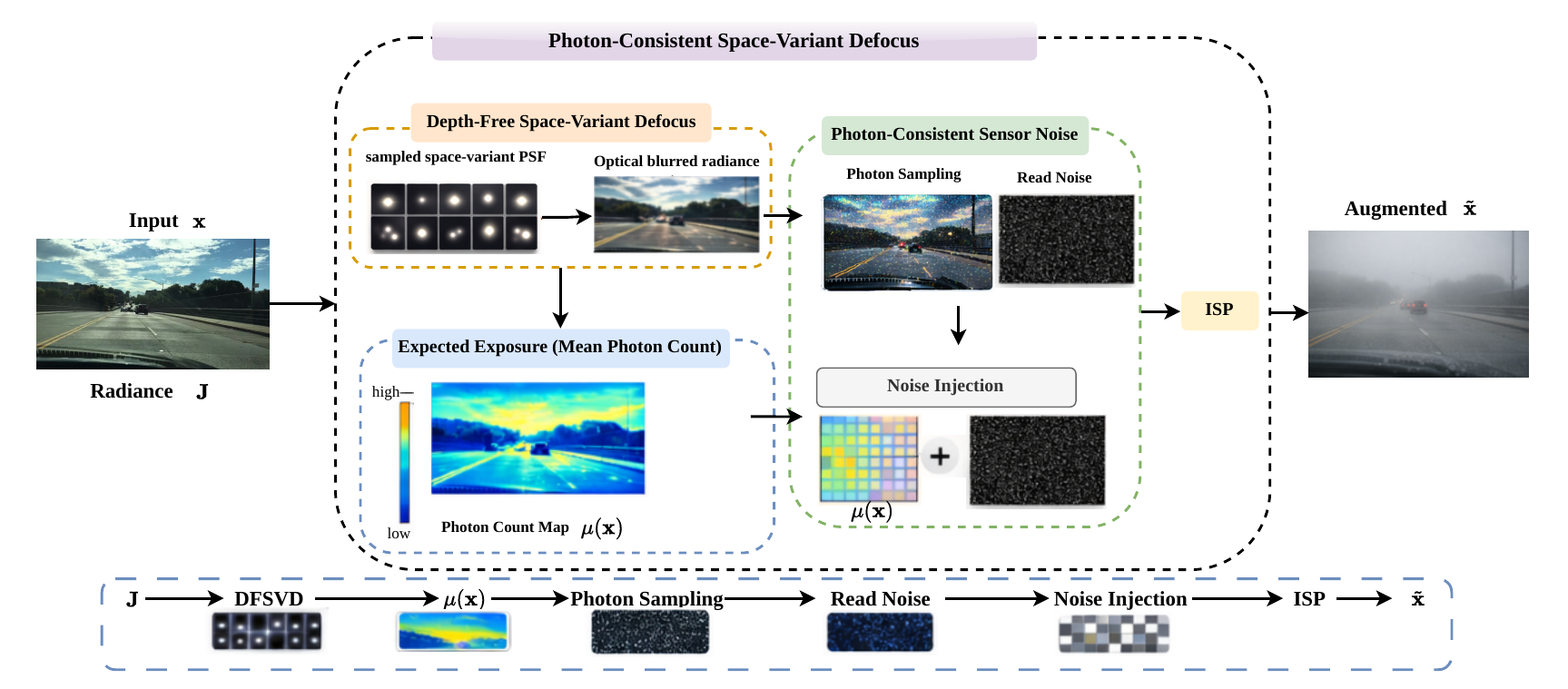}
    \caption{Overview of the proposed forward imaging-based augmentation framework.}
    \label{fig:fw}
\end{figure*}

\subsection{Standard camera formation and motivation}

A conventional camera forms an image through optical, sensor, and rendering stages. Incident scene radiance is first spatially integrated by the camera point spread function (PSF), producing the exposure received by the sensor. The sensor converts this exposure into a linear measurement affected by photon-dependent sensor noise and approximately signal-independent electronic read noise. Finally, an image signal processor (ISP) maps the linear measurement to a display-referred image $\mathbf{x}\in\mathbb{R}^{H\times W\times 3}$ \citep{isp1,isp2,cmu_imaging}. This process can be summarized as
\begin{equation}
\text{\tiny{scene radiance}}\rightarrow \text{\tiny{optical integration}}\rightarrow \text{\tiny{sensor exposure}} \rightarrow \text{\tiny{read noise}} \rightarrow \mathbf{y}\xrightarrow{\text{ISP}}\mathbf{x}
\label{eq:original}
\end{equation}
where $\mathbf{y}$ denotes the linear sensor measurement. We express the rendering stage as
\begin{equation}
\mathbf{x}
=
\text{ISP}(\mathbf{y})=\mathrm{clip}\!\left(
T\!\left(
\mathbf{M}(\mathbf{w}\odot\mathbf{y})
\right)
\right)
\end{equation}
where $\odot$ denotes channel-wise multiplication, $\mathbf{w}\in\mathbb{R}_{+}^{3}$ is the white-balance gain, and $\mathbf{M}\in\mathbb{R}^{3\times3}$ is the color-correction matrix. The tone response is defined as
\begin{equation}
T(\zeta)
=
\left(
\frac{\zeta}{\zeta+\alpha_{\mathrm{tm}}}
\right)^{1/\gamma_{\mathrm{tm}}}
\end{equation}
where $\alpha_{\mathrm{tm}}>0$ controls the roll-off, $\gamma_{\mathrm{tm}}$ is the gamma exponent, and $\mathrm{clip}(\cdot)$ restricts the output to the valid image range. 
The optical and sensor stages are inherently coupled. Optical integration determines local sharpness while redistributing radiance across sensor pixels, thereby changing their expected photon exposure and corresponding sensor-noise statistics. Consequently, variations in optical integration induce exposure-dependent changes in sensor noise rather than independent blur and noise effects.
Motivated by this dependency, our framework modifies the optical and sensor stages jointly in the ISP domain. 
We introduce depth-free space-variant defocus (DFSVD) to model spatially varying optical integration as exposure without requiring depth information, together with exposure-conditioned sensor model that samples Poisson--Gaussian measurements conditioned on the resulting exposure before the ISP maps them back to image space.
Varying these coupled stages expands the effective source distribution through interacting changes in camera acquisition. Finally, the overall framework is illustrated in \cref{fig:fw}.

\subsection{Overview of proposed method}
Given a training image $\mathbf{x}$, our method generates an augmented image $\tilde{\mathbf{x}}$ by traversing the camera image-formation process in two stages: first in reverse to estimate an intermediate radiance representation, and then forward to simulate image capture. We consider the general object-detection setting in which only a display-referred image is available, while the original scene radiance, sensor exposure, and camera parameters are unknown. We first map the input image to the intensity range to obtain radiance proxy:
\begin{equation}
\mathbf{J}
=
T^{-1}(t)
=
\alpha_{\mathrm{tm}}\,
\frac{t^{\gamma_{\mathrm{tm}}}}{1-t^{\gamma_{\mathrm{tm}}}}
\label{eq:inv_tone_gamma}
\end{equation}
Starting from $\mathbf{J}$, our DFSVD modifies the optical integration stage by mapping $\mathbf{J}$ to a blurred radiance $\bar{\mathbf{J}}$.
The read noise stage then treats $\bar{\mathbf{J}}$ as an exposure $\boldsymbol{\mu}=\mathbf{g}\odot\bar{\mathbf{J}}$ and draws exposure-conditioned noisy measurement $\mathbf{y}=\mathcal{Q}_{\alpha,\sigma_r}(\boldsymbol{\mu})$, which ties the noise statistics to the exposure set by the optics. Both $\boldsymbol{\mu}$ and $\mathbf{g}$, like $\mathbf{y}$, are three-channel (R/G/B) quantities. The complete augmentation pipeline is therefore
\begin{equation}
\mathbf{x}\;\mapsto\;\mathbf{J}\;\xrightarrow{\ \mathrm{DFSVD}\ }\;\bar{\mathbf{J}}
\;\xrightarrow{\ \boldsymbol{\mu}=\mathbf{g}\odot\bar{\mathbf{J}}\ }\;\boldsymbol{\mu}
\;\xrightarrow{\ \mathcal{Q}_{\alpha,\sigma_r}\ }\;\mathbf{y}
\;\xrightarrow{\ \mathrm{ISP}\ }\;\tilde{\mathbf{x}}
\label{eq:full_chain}
\end{equation}
Finally, our proposed method is illustrated in \cref{fig:fw}, where the forward pipeline jointly models optical integration during image capture and exposure-conditioned sensor noise. The DFSVD and exposure-conditioned sensor noise (ECSN) models are detailed in the following subsections.

\subsection{Depth-free space-variant defocus}
\label{sec:sv_defocus}
We render defocus as a space-variant Gaussian blur~\cite{space_variant_conv}, where each pixel is replaced by a local radiance average whose spread is determined by a per-pixel blur radius $r(x)$. A direct implementation, however, can mix radiance across object boundaries, causing background leakage into defocused foreground objects. To prevent this, we introduce an occlusion-aware refinement that performs the blur separately within each object region and the background, with region-wise normalization ensuring that each pixel receives radiance only from its corresponding region. Let $\{M_i(x)\in[0,1]\}_{i=1}^{N}$ denote soft masks for the $N$ annotated objects, let $M_0$ denote the background mask, and let $\{\alpha_i(x)\}_{i=0}^{N}$ be compositing weights satisfying $\sum_{i=0}^{N}\alpha_i(x)=1$.
We define the blurred radiance as
\begin{align}
\bar{\mathbf{J}}_i(x)
&= \frac{\displaystyle\int_{\Omega} \mathbf{J}(u)\,M_i(u)\,h_x(u-x)\,du}
{\displaystyle\int_{\Omega} M_i(x+z)\,h_x(z)\,dz} \\
\bar{\mathbf{J}}(x)
&= \sum_{i=0}^{N} \alpha_i(x)\,\bar{\mathbf{J}}_i(x)
\label{eq:sv-conv-masked}
\end{align}
where the per-pixel kernel is an isotropic Gaussian whose width is fixed by the local PSF blur radius:
\begin{equation}
h_x(z)=\exp\!\Big(-\tfrac{\|z\|_2^2}{2\,\sigma^2(x)}\Big),
\qquad
\sigma(x)=\tfrac{r(x)}{\sqrt{2}}
\label{eq:sv-conv}
\end{equation}
The masks $M_i$ come directly from the ground-truth boxes. We dilate each box and let its weight decay smoothly across the boundary, which needs no segmentation labels (details in the technical supplement). 

The operator is determined by the blur field $r(x)$ that is physically the thin-lens circle of confusion and depends on scene depth. For a surface at depth $Z(x)$ under focus distance $s_f$, the thin-lens geometry gives \cite{yang2023aberration}:
\begin{equation}
r_{\mathrm{depth}}(x) \;=\; \tfrac{1}{2}\,\kappa\,\frac{|s_f - Z(x)|}{Z(x)}
\label{eq:coc_depth}
\end{equation}
where $\kappa$ is an optics constant collecting the focal length, aperture, and pixel pitch. 
In practical object-detection settings, ground-truth depth maps and camera parameters are not consistently available across datasets. A defocus model that depends on depth and focal information would therefore be restricted to datasets with additional annotations or sensor metadata. To make the formulation applicable when such information is unavailable, we approximate the depth-dependent factor $|s_f-Z(x)|/Z(x)$ in \cref{eq:coc_depth} using a deterministic optical prior $m(x)$ and a smooth stochastic field $s(x)$:
\begin{equation}
r(x)
=
\mathrm{clip}\!\left(
\tfrac{1}{2}\kappa\,m(x)\,s(x),
0,
r_{\max}
\right)
\label{eq:r_depthfree}
\end{equation}
where $r_{\max}$ bounds the maximum blur radius. The theoretical justification of this approximation, including its uniform approximation guarantee and an explicit error bound with respect to the smoothing scale, is provided in the Technical Supplement. 
The optical prior models a smooth radial variation in sharpness:
\begin{equation}
m(x)
=
1+\gamma\rho(x)^p,
\qquad
\rho(x)=\|x-c\|_2/R\in[0,1]
\label{eq:m-radial}
\end{equation}
where $c$ is the image center, $R$ is a normalizing radius, $\gamma$ controls the magnitude of the radial variation, and $p$ determines its spatial profile. While $m(x)$ specifies a deterministic radial trend, $s(x)$ introduces smooth sample-specific deviations from this structure, allowing the blur pattern to vary across augmented images.
Because depth and surface geometry generally vary coherently over local image regions, we model this component following the smooth Gaussian random field:

\begin{align}
\mathrm{Cov}\!\big[G(x),G(y)\big] &= \exp\!\Big(-\tfrac{\|x-y\|_2^2}{2\ell^2}\Big) \\
s(x) &= \frac{G(x)-\min G}{\max G-\min G}
\label{eq:grf}
\end{align}
where the correlation length $\ell$ fixes the spatial scale over which the blur varies. The field $s(x)$ controls only the spatial variation of the blur radius while radiance mixing across object boundaries is handled separately by the region-wise filtering in \cref{eq:sv-conv-masked}.

\textbf{Ground-truth-aware label-safety.}
The field above ignores the annotations, so a strong random draw can blur a small object until it no longer supports its bounding box. To prevent this, we bound the blur inside each ground-truth box by a fraction of the object size (below 0.01). Let $\mathcal{B}$ be the set of boxes and $w_{\min}(x)$ the smallest diagonal length among the boxes that cover $x$, set to $+\infty$ where no box covers $x$, we clamp the radius:
\begin{equation}
r(x)\;\leftarrow\;\min\!\big(r(x),\;\eta\,w_{\min}(x)\big), \qquad \eta\in(0,1)
\label{eq:cap-inside-box}
\end{equation}
Because the bound scales with object size, large objects can still receive strong blur while small ones remain recognizable. The result is the final radius field $r(x)$, strong on the background and bounded on annotated objects.

\subsection{Exposure-conditioned sensor noise model}
\label{sec:pc_noise}
DFSVD changes the optically integrated radiance and therefore alters the expected exposure at each pixel, and this exposure in turn governs the noise statistics. We utilize the standard Poisson-Gaussian formulation \cite{photon_standard} to model sensor noise in the linear exposure domain. Specifically, light arrives at the sensor in discrete quanta, and under independence assumptions the photon count collected at pixel $x$ follows $N(x)\sim \mathrm{Poisson}(\lambda(x))$ with $\lambda(x)$ is proportional to irradiance integrated over the exposure time. This implies $\mathbb{E}[N(x)]=\lambda(x)$ and $\mathrm{Var}[N(x)]=\lambda(x)$, yielding signal-dependent noise. Photon-to-electron conversion with quantum efficiency $\eta_q$ preserves Poisson statistics, so the number of electrons $E(x)\sim \mathrm{Poisson}(\eta_q\lambda(x))$. In addition, camera electronics contribute approximately signal-independent read noise.
Let $\mu(x)$ denote the expected linear exposure after optical integration. Using the DFSVD output $\bar{\mathbf{J}}$ from \cref{sec:sv_defocus}, we define
\begin{equation}
\mu(x) \;=\; g \cdot \bar{\mathbf{J}}(x)
\label{eq:mu}
\end{equation}
where $g>0$ is the exposure gain. We then sample the noisy linear measurement with a Poisson-Gaussian model \cite{poissian_gaussian}:
\begin{equation}
y(x)
=
\mathcal{Q}_{\alpha,\sigma_r}(\mu)(x)
:=
\frac{1}{\alpha}\,\mathrm{Poisson}\!\left(\alpha\,\mu(x)\right) + \epsilon(x)
\label{eq:pg_noise}
\end{equation}
where $\epsilon(x)\sim\mathcal{N}(0,\sigma_r^2)$, $\alpha>0$ controls the shot-noise scale and $\sigma_r\ge 0$ is the standard deviation of signal-independent read noise. 
For notational simplicity we omit the channel index: \cref{eq:pg_noise} is applied independently to each color channel (i.e., per-pixel RGB components), and in practice $\alpha$ and $\sigma_r$ are sampled per image to account for camera/ISP variability across datasets.
This yields
\begin{equation}
\mathrm{Var}[y(x)] \;=\; \tfrac{1}{\alpha}\mu(x) + \sigma_r^2
\end{equation}
so the variance increases with exposure, as expected for photon-limited sensing. The key coupling is enforced by the formation order in \cref{eq:mu}--\cref{eq:pg_noise}: optical integration determines the mean exposure $\mu$, and the Poisson variance is conditioned on that mean. The resulting noisy measurement $\mathbf{y}$ is finally rendered back to image space by the ISP, completing the forward chain of \cref{eq:full_chain}. 
\section{Experiment}
\label{sec:exp}

\subsection{Dataset Settings}
Similar to existing DGOD methods, we employ common DGOD benchmarks for evaluating DGOD methods, including: \textbf{\textit{Diverse Weather (DW):}} Train on Daytime-Clear (DC) split (19,395 training and 8,313 validation images), evaluate on Night-Sunny (NS - 26,158 images), Daytime-Foggy (DF - 3,775 images), Dusk-Rainy (DR - 3,501 images), and Night-Rainy (NR - 2,494 images), following \cite{single_dgod,diffusion_dgod}; \textbf{\textit{Real to Artistic (R2A):}} Train on PASCAL VOC 2007 and 2012 splits (16,551 training and 5K validation images), evaluate on Clipart (1K images), Comic (2K images) and Watercolor (2K images), following \cite{divalign}; and \textbf{\textit{Cityscapes-C (C2C):}} Train on Cityscapes split (2,975 training and 500 validation images), evaluate on 15 different corruption types at 5 severity levels for Cityscapes, following \cite{oadg}.

\begin{table}[ht]
\centering
 
\resizebox{0.99\linewidth}{!}{%
\begin{tabular}{|c|lc|c|| ccccc|}
\hline
\multicolumn{1}{|l|}{\multirow{1}{*}{\textbf{Backbone}}} & \multicolumn{1}{c}{\textbf{Methods}} & \multicolumn{1}{c|}{\textbf{Venue}}                    & \multicolumn{1}{c||}{\color[HTML]{C0C0C0} \textbf{Val}} & \multicolumn{1}{c}{\textbf{NS}}   & \multicolumn{1}{c}{\textbf{DF}}   & \multicolumn{1}{c}{\textbf{DR}}   & \multicolumn{1}{c|}{\textbf{NR}}   & \textbf{Avg.}   \\ \hline 



\multirow{26}{*}{\textbf{\scriptsize{R101}}} & \multicolumn{8}{c|}{\textbf{Classification-based DG methods on DGOD}} \\ 

 & \multicolumn{1}{l}{$^\triangleright$SW \cite{sw}} & ICCV'19                & \multicolumn{1}{c||}{\color[HTML]{C0C0C0} 50.6}        & \multicolumn{1}{c}{33.4}          & \multicolumn{1}{c}{30.8}            & \multicolumn{1}{c}{26.3}            & \multicolumn{1}{c|}{13.7}          & 26.1            \\ 
& \multicolumn{1}{l}{$^\triangleright$IBN-Net \cite{ibn_net}}  & ICCV'19               & \multicolumn{1}{c||}{ \color[HTML]{C0C0C0} 49.7}        & \multicolumn{1}{c}{32.1}          & \multicolumn{1}{c}{29.6}            & \multicolumn{1}{c}{26.1}            & \multicolumn{1}{c|}{14.3}          & 25.5            \\ 
 & \multicolumn{1}{l}{$^\triangleright$IterNorm \cite{iter_norm}}  & CVPR'19               & \multicolumn{1}{c||}{\color[HTML]{C0C0C0} 43.9}        & \multicolumn{1}{c}{29.6}          & \multicolumn{1}{c}{28.4}            & \multicolumn{1}{c}{22.8}            & \multicolumn{1}{c|}{12.6}          & 23.4            \\ 
 & \multicolumn{1}{l}{$^\triangleright$ISW \cite{isw}}   & CVPR'21              & \multicolumn{1}{c||}{\color[HTML]{C0C0C0} 51.3}        & \multicolumn{1}{c}{33.2}          & \multicolumn{1}{c}{31.8}            & \multicolumn{1}{c}{25.9}            & \multicolumn{1}{c|}{14.1}          & 26.3            \\ 
 & \multicolumn{1}{l}{$^\triangleright$SHADE \cite{shade}} & ECCV'22                & \multicolumn{1}{c||}{-}        & \multicolumn{1}{c}{33.9}          & \multicolumn{1}{c}{33.4}            & \multicolumn{1}{c}{29.5}            & \multicolumn{1}{c|}{16.8}          & 28.4            \\
 & \multicolumn{8}{c|}{\textbf{Augmentation-only DGOD methods}}                                                                                                                                                                                                                    \\ 
                                        & \multicolumn{1}{l}{$^\triangleright$OA-Mix \cite{oadg}} & AAAI'24                   & \multicolumn{1}{c||}{\color[HTML]{C0C0C0} 56.4}        & \multicolumn{1}{c}{38.6}          & \multicolumn{1}{c}{38.1}          & \multicolumn{1}{c}{33.8}          & \multicolumn{1}{c|}{14.8}          & 31.3            \\  
                                        & \multicolumn{1}{l}{$^\triangleright$Div \cite{divalign}}  & CVPR'24                     & \multicolumn{1}{c||}{\color[HTML]{C0C0C0} 50.6}        & \multicolumn{1}{c}{39.4}          & \multicolumn{1}{c}{35.6}          & \multicolumn{1}{c}{37}            & \multicolumn{1}{c|}{22}            & 33.5            \\ 
                                        & \multicolumn{1}{l}{$^\triangleright$PhysAug \cite{physaug_dgod}} & AAAI'25                   & \multicolumn{1}{c||}{\color[HTML]{C0C0C0} 60.2}        & \multicolumn{1}{c}{44.9}          & \multicolumn{1}{c}{40.8}          & \multicolumn{1}{c}{41.2}          & \multicolumn{1}{c|}{23.1}          & 37.5            \\ 
                                        & \multicolumn{2}{>{\cellcolor{blue!15}}c|}{\textbf{Ours.}}                               & \multicolumn{1}{>{\cellcolor{blue!15}}c||}{\color[HTML]{C0C0C0} 59}        & \multicolumn{1}{>{\cellcolor{blue!15}}c}{43.9}            & \multicolumn{1}{>{\cellcolor{blue!15}}c}{41.6}          & \multicolumn{1}{>{\cellcolor{blue!15}}c}{\textbf{43.1}} & \multicolumn{1}{>{\cellcolor{blue!15}}c|}{\textbf{26.8}} & {{\cellcolor{blue!15}}\textbf{38.9}}    \\ 
 & \multicolumn{8}{c|}{\textbf{DGOD methods with auxiliary loss functions}}                                                                                                                                                                                                                          \\ 
                                        & \multicolumn{1}{l}{$^\triangleright$SDGOD \cite{single_dgod}}  & CVPR'22                   & \multicolumn{1}{c||}{\color[HTML]{C0C0C0} 56.1}        & \multicolumn{1}{c}{36.6}          & \multicolumn{1}{c}{33.5}          & \multicolumn{1}{c}{28.2}          & \multicolumn{1}{c|}{16.6}          & 28.7            \\  
                                        & \multicolumn{1}{l}{$^\triangleright$OADG \cite{oadg}}   & AAAI'24                   & \multicolumn{1}{c||}{\color[HTML]{C0C0C0} 55.8}        & \multicolumn{1}{c}{38}            & \multicolumn{1}{c}{38.3}          & \multicolumn{1}{c}{33.9}          & \multicolumn{1}{c|}{16.8}          & 31.8            \\ 
                                        & \multicolumn{1}{l}{$^\triangleright$G-NAS \cite{gnas_dgod}} & AAAI'24                     & \multicolumn{1}{c||}{\color[HTML]{C0C0C0} 58.4}        & \multicolumn{1}{c}{45}            & \multicolumn{1}{c}{36.4}          & \multicolumn{1}{c}{35.1}          & \multicolumn{1}{c|}{17.4}          & 33.5            \\ 
                                        & \multicolumn{1}{l}{$^\triangleright$UFR \cite{unbias_dgod}} & CVPR'24                       & \multicolumn{1}{c||}{\color[HTML]{C0C0C0} 58.6}        & \multicolumn{1}{c}{40.8}          & \multicolumn{1}{c}{39.6}          & \multicolumn{1}{c}{33.2}          & \multicolumn{1}{c|}{19.2}          & 33.2            \\  
                                        & \multicolumn{1}{l}{$^\triangleright$DivAlign \cite{divalign}} & CVPR'24                  & \multicolumn{1}{c||}{\color[HTML]{C0C0C0} 52.8}        & \multicolumn{1}{c}{42.5}          & \multicolumn{1}{c}{37.2}          & \multicolumn{1}{c}{38.1}          & \multicolumn{1}{c|}{{24.1}}    & 35.5            \\  
                                        & \multicolumn{1}{l}{$^\triangleright$SRCD \cite{srcd}} & TNNLS'25                     & \multicolumn{1}{c||}{-}           & \multicolumn{1}{c}{36.7}          & \multicolumn{1}{c}{35.9}          & \multicolumn{1}{c}{28.8}          & \multicolumn{1}{c|}{17}            & 29.6            \\  
                                        & \multicolumn{8}{c|}{\textbf{LLM/VLMs based DGOD methods}}                                                                                                                                                                                                                      \\ 
                                        & \multicolumn{1}{l}{$^\triangleright$CLIP Gap (Vidit et al. 2023)} & CVPR'23                  & \multicolumn{1}{c||}{\color[HTML]{C0C0C0} 51.3}        & \multicolumn{1}{c}{36.9}          & \multicolumn{1}{c}{38.5}          & \multicolumn{1}{c}{32.3}          & \multicolumn{1}{c|}{18.7}          & 31.6            \\ 
                                        & \multicolumn{1}{l}{$^\triangleright$PDOD \cite{pdod}} & CVPR'24                      & \multicolumn{1}{c||}{\color[HTML]{C0C0C0} 53.6}        & \multicolumn{1}{c}{38.5}          & \multicolumn{1}{c}{39.1}          & \multicolumn{1}{c}{33.7}          & \multicolumn{1}{c|}{19.2}          & 32.6           \\  
                                        & \multicolumn{1}{l}{$^\triangleright$VLTDet \cite{vltdet_accv2024}} & ACCV'24                   & \multicolumn{1}{c||}{\color[HTML]{C0C0C0} 60.5}        & \multicolumn{1}{c}{44.6}          & \multicolumn{1}{c}{42.3}          & \multicolumn{1}{c}{38.4}          & \multicolumn{1}{c|}{22.1}          & 36.9           \\  
                                        & \multicolumn{1}{l}{$^\triangleright$VLM-DGOD \cite{vlm_dgod}}  & MM'25                  & \multicolumn{1}{c||}{\color[HTML]{C0C0C0} 59.8}        & \multicolumn{1}{c}{45}            & \multicolumn{1}{c}{42.1}          & \multicolumn{1}{c}{{41.3}}    & \multicolumn{1}{c|}{23.8}          & 38.1           \\  
                                        & \multicolumn{1}{l}{$^\triangleright$GDD \textit{\scriptsize{(Diff. Guided)}}\cite{diffusion_dgod}} & CVPR'25     & \multicolumn{1}{c||}{-}           & \multicolumn{1}{c}{\textbf{49.3}}          & \multicolumn{1}{c}{\textbf{44.7}}          & \multicolumn{1}{c}{37.1}          & \multicolumn{1}{c|}{20}            & {37.8}      \\  
                                        & \multicolumn{1}{l}{$^\triangleleft$Boost \textit{\scriptsize{(Diff. Guided)}}\cite{ddt_iccv2025}}    & ICCV'25       & \multicolumn{1}{c||}{-}           & \multicolumn{1}{c}{47.7} & \multicolumn{1}{c}{44.4} & \multicolumn{1}{c}{38.4}          & \multicolumn{1}{c|}{20.9}          & 37.3 \\ 
                                        & \multicolumn{1}{l}{$^\triangleleft$Bridge \textit{\scriptsize{(Diff. Guided)}} \cite{bridge}}   & CVPR'26   & \multicolumn{1}{c||}{-}           & \multicolumn{1}{c}{48.6}          & \multicolumn{1}{c}{44.5}          & \multicolumn{1}{c}{38.4}          & \multicolumn{1}{c|}{22.4}          & {38.5}  \\ \hline
\multirow{3}{*}{\textbf{\scriptsize{DINOv2-L}}} & \multicolumn{1}{l}{$^\triangleleft$DINOv2 \cite{dinov2}} & TMLR'24                   & \multicolumn{1}{c||}{-}        & \multicolumn{1}{c}{44.7}          & \multicolumn{1}{c}{40.7}          & \multicolumn{1}{c}{43.8}          & \multicolumn{1}{c|}{33.8}          & 40.8           \\ 
& \multicolumn{1}{l}{$^\triangleleft$Bridge \cite{bridge}} & CVPR'26                   & \multicolumn{1}{c||}{-}        & \multicolumn{1}{c}{49.3}          & \multicolumn{1}{c}{44.0}          & \multicolumn{1}{c}{48.7}          & \multicolumn{1}{c|}{37.0}          & 44.8            \\ 
& \multicolumn{2}{>{\cellcolor{blue!15}}c|}{\textbf{Ours.}}                   & \multicolumn{1}{>{\cellcolor{blue!15}}c||}{\color[HTML]{C0C0C0} 61.2}        & \multicolumn{1}{>{\cellcolor{blue!15}}c}{\textbf{49.7}}          & \multicolumn{1}{>{\cellcolor{blue!15}}c}{\textbf{45.6}}          & \multicolumn{1}{>{\cellcolor{blue!15}}c}{\textbf{49.5}}          & \multicolumn{1}{>{\cellcolor{blue!15}}c|}{\textbf{41.8}}          & {\cellcolor{blue!15}}\textbf{46.7}            \\ \hline

\multirow{3}{*}{\textbf{\scriptsize{SAM-H}}} & \multicolumn{1}{l}{$^\triangleleft$SAM \cite{sam}} & ICCV'23                   & \multicolumn{1}{c||}{-}        & \multicolumn{1}{c}{45.0}          & \multicolumn{1}{c}{41.2}          & \multicolumn{1}{c}{41.3}          & \multicolumn{1}{c|}{26.1}          & 38.4            \\ 
& \multicolumn{1}{l}{$^\triangleleft$Bridge \cite{bridge}} & CVPR'26                   & \multicolumn{1}{c||}{-}        & \multicolumn{1}{c}{48.0}          & \multicolumn{1}{c}{42.7}          & \multicolumn{1}{c}{44.3}          & \multicolumn{1}{c|}{28.6}          & 40.9           \\ 
& \multicolumn{2}{>{\cellcolor{blue!15}}c|}{\textbf{Ours.}}                   & \multicolumn{1}{>{\cellcolor{blue!15}}c||}{\color[HTML]{C0C0C0} 60.8}        & \multicolumn{1}{>{\cellcolor{blue!15}}c}{\textbf{49.2}}          & \multicolumn{1}{>{\cellcolor{blue!15}}c}{\textbf{44.1}}          & \multicolumn{1}{>{\cellcolor{blue!15}}c}{\textbf{45.8}}          & \multicolumn{1}{>{\cellcolor{blue!15}}c|}{\textbf{31.2}}          & {\cellcolor{blue!15}}\textbf{42.6}            \\ \hline

\multirow{3}{*}{\textbf{\scriptsize{DINOv3-L}}} & \multicolumn{1}{l}{$^\triangleleft$DINOv3 \cite{dinov3}} &  TMLR'25                   & \multicolumn{1}{c||}{-}        & \multicolumn{1}{c}{52.0}          & \multicolumn{1}{c}{46.6}          & \multicolumn{1}{c}{50.7}          & \multicolumn{1}{c|}{45.1}          & 48.6            \\ 
& \multicolumn{1}{l}{$^\triangleleft$Bridge \cite{bridge}} & CVPR'26                   & \multicolumn{1}{c||}{-}        & \multicolumn{1}{c}{54.6}          & \multicolumn{1}{c}{48.1}          & \multicolumn{1}{c}{53.8}          & \multicolumn{1}{c|}{46.7}          & 50.8           \\ 
& \multicolumn{2}{>{\cellcolor{blue!15}}c|}{\textbf{Ours.}}                   & \multicolumn{1}{>{\cellcolor{blue!15}}c||}{\color[HTML]{C0C0C0} 62.5}        & \multicolumn{1}{>{\cellcolor{blue!15}}c}{\textbf{55.3}}          & \multicolumn{1}{>{\cellcolor{blue!15}}c}{\textbf{49.3}}          & \multicolumn{1}{>{\cellcolor{blue!15}}c}{\textbf{54.1}}          & \multicolumn{1}{>{\cellcolor{blue!15}}c|}{\textbf{48.3}}          & {\cellcolor{blue!15}}\textbf{51.8}            \\ \hline
\end{tabular}
}
\caption{Performance on Diverse Weather benchmark. $\triangleright$: results are obtained directly from \cite{diffusion_dgod,ddt_iccv2025}. $\triangleleft$: results are obtained directly from \cite{bridge}}
\label{table:dwd}
\end{table}

\subsection{Implementation details}
We first describe the implementation details of our proposed method. We set $r_{\max}=6.0$, and $\alpha$ drawn from an ISO-proxy range $[200,3200]$~\cite{poissian_gaussian}; label-safety uses $\eta\in[0.10,0.20]$ and applies only to very small objects. The remaining parameters are fixed across all benchmarks. The exposure gain \(g\), read-noise level \(\sigma_r\) follow established sensor-noise and ISO-dependent camera models \cite{poissian_gaussian,emva1288}, while the ISP parameters \(\mathbf{w}\), \(\mathbf{M}\), \(\alpha_{\mathrm{tm}}\), and \(\gamma_{\mathrm{tm}}\) are sampled from fixed ranges derived from conventional camera pipelines \cite{brooks2019unprocessing,srgb}. For completeness, the full parameter ranges and sampling procedures, including those for the stochastic-field parameters \(\ell\), \(\kappa\), \(\gamma\), and \(p\), are provided in the technical supplement.

For a fair comparison with prior DGOD methods, we adopt the same model configurations, training schedules, and evaluation protocols. Specifically, Faster R-CNN \cite{faster_rcnn} is used as the detection framework. Following existing settings, we use pretrained ResNet-101 (R101) backbones for DW and R2A and ResNet-50 (R50) backbone for Cityscapes-C. We additionally evaluate the method with large pretrained vision backbones, including DINOv2-Large (DINOv2-L), SAM-Huge (SAM-H), and DINOv3-Large (DINOv3-L), across all three benchmarks. Our method was implemented using MMDetection (seed=42) and conducted on the NVIDIA H200 GPU 141GB. We use train/val split of source domain to train and select the best checkpoint, then evaluate the model on unseen datasets. We utilize the mean Average Precision (mAP50) as metrics to evaluate the performance of our method on each unseen test set, and average mAP50 across unseen datasets of each benchmark.


\subsection{Results and comparisons}
\begin{table}[ht]
\centering

\resizebox{0.99\linewidth}{!}{%

\begin{tabular}{|ccc|c|cccc|}
\hline
\multicolumn{1}{|c|}{\textbf{Backbone}}  & \multicolumn{1}{c}{\textbf{Method}}       & \multicolumn{1}{c|}{\textbf{Venue}}                                                             & \multicolumn{1}{l||}{\color[HTML]{C0C0C0} \textbf{Val}}                                                & \multicolumn{1}{l}{\textbf{Cli.}} & \multicolumn{1}{l}{\textbf{Com.}} & \multicolumn{1}{l|}{\textbf{Wat.}} & \textbf{Avg.}  \\ \hline

\multirow{21}{*}{\textbf{\scriptsize{R101}}} & \multicolumn{7}{|c|}{\textbf{Domain adaptation OD methods}}                                                                                                                                                                                              \\ 
  & \multicolumn{1}{|l}{$^\triangledown$SWDA \cite{swda}}    & CVPR'19                 & \multicolumn{1}{c||}{-}                & \multicolumn{1}{c}{-}             & \multicolumn{1}{c}{29.4}           & \multicolumn{1}{c|}{53.3}                & -          \\ 
  & \multicolumn{1}{|l}{$^\triangledown$DBGL \cite{dbgl}}   & ICCV'21                 & \multicolumn{1}{c||}{-}                & \multicolumn{1}{c}{-}             & \multicolumn{1}{c}{29.7}           & \multicolumn{1}{c|}{53.8}                & -          \\ 
  & \multicolumn{1}{|l}{$^\triangledown$AT \cite{at}}     & CVPR'22               & \multicolumn{1}{c||}{-}                & \multicolumn{1}{c}{49.3}             & \multicolumn{1}{c}{-}           & \multicolumn{1}{c|}{59.9}                & -          \\
\hline
\end{tabular}
}
 \caption{Performance on Real to Artistic benchmark. $\triangledown$: results are obtained directly from \cite{diffusion_dgod,ddt_iccv2025}. $\triangleleft$: results are obtained directly from \cite{bridge}}
\label{table:voc}
\end{table}

\begin{table*}[!t]
\centering

\resizebox{0.99\textwidth}{!}{%

\begin{tabular}{|c|lc|ccccccccccccccccc|}
\hline
\multicolumn{1}{|l|}{\multirow{2}{*}{\textbf{Backbone}}} & \multicolumn{1}{|c}{\multirow{2}{*}{\textbf{Methods}}} &\multicolumn{1}{c|}{\multirow{2}{*}{\textbf{Venue}}} & \multicolumn{1}{c|}{\multirow{2}{*}{\color[HTML]{C0C0C0} \textbf{Val}}} & \multicolumn{3}{c|}{\textbf{Noise}}                                                                                & \multicolumn{4}{c|}{\textbf{Blur}}                                                                                                                        & \multicolumn{3}{c|}{\textbf{Weather}}                                                                              & \multicolumn{5}{c|}{\textbf{Digital}}                                                                                                                                                               & \multirow{2}{*}{\textbf{Avg}} \\ \cline{5-19}
& \multicolumn{1}{|c}{}                                  & \multicolumn{1}{c|}{} & \multicolumn{1}{c|}{}                                & \multicolumn{1}{c}{\textbf{Gauss.}} & \multicolumn{1}{c}{\textbf{Shot}}  & \multicolumn{1}{c|}{\textbf{Impulse}} & \multicolumn{1}{c}{\textbf{Defocus}} & \multicolumn{1}{c}{\textbf{Glass}}  & \multicolumn{1}{c}{\textbf{Motion}} & \multicolumn{1}{c|}{\textbf{Zoom}}  & \multicolumn{1}{c}{\textbf{Snow}}   & \multicolumn{1}{c}{\textbf{Frost}}  & \multicolumn{1}{c|}{\textbf{Fog}}    & \multicolumn{1}{c}{\textbf{Bright}} & \multicolumn{1}{c}{\textbf{Contrast}} & \multicolumn{1}{c}{\textbf{Elastic}} & \multicolumn{1}{c|}{\textbf{Pixel}}   & \multicolumn{1}{c|}{\textbf{JPEG}}  &                               \\
\hline
\end{tabular}
}
 \caption{Performance on Cityscapes-C benchmark. $\triangleright$: results are obtained directly from \cite{diffusion_dgod,ddt_iccv2025}.}
\label{table:corruption}
\end{table*}

We compare our method against prior DGOD methods in \cref{table:corruption,table:dwd,table:voc} (class-wise performance is reported in the technical supplement). In all tables, bold denote the best results, '-' indicates the lack of information (\eg, missing performance report or missing information), and $(^\triangleright,^\triangleleft,^\triangledown)$ indicates the results are obtained from referred works. Performance of our method is highlighted in \colorbox{blue!15}{light blue} in the tables. 

The comprehensive evaluations demonstrate that our method consistently achieves SOTA average performance across diverse model architectures, with particularly pronounced improvements under severe domain shifts, such as Comic in R2A, NR in DW, and Gaussian noise, impulse noise, zoom blur, and snow in C2C. It also compares favorably with several domain adaptation methods (\cref{table:voc}), despite not using any data from the unseen target domains. 
Notably, the compared DGOD methods already employ diverse augmentation strategies, such as blur, noise, weather and digital corruptions (Div, DivAlign), illumination changes (PhysAug), color and spatial transformations, frequency-domain perturbations, and histogram- or pixel-level matching (OA-Mix, OADG, GDD, Boost, Bridge). The clear performance margins over these methods indicate that modeling coupled variations through a forward imaging pipeline is more effective than applying them as independent post-capture transformations. Moreover, by systematically altering source-domain texture and appearance cues during image formation, our augmentation reduces reliance on these unstable signals and encourages greater use of object shape and spatial structure. This interpretation is consistent with its broad improvements across synthetic corruptions in C2C, artistic shifts in R2A, and adverse weather conditions in DW.

\subsection{Ablation study and analysis}
We further provide a more in-depth experimental analysis of our method, including component ablation studies using the R101 on the DW and R2A benchmarks.

\textbf{Ablation study 1:} \cref{tab:ablation_diverse_weather_components} evaluates the individual and joint contributions of DFSVD and ECSN. Both components substantially improve the baseline when applied independently, with DFSVD providing larger gains than ECSN, indicating that spatially varying optical integration is the primary contributor to the improved robustness. Combining DFSVD with ECSN further increases the average performance. These consistent improvements indicate that exposure-conditioned sensor noise complements the optical variation introduced by DFSVD, making the complete forward-imaging pipeline more effective than either component alone. 
\begin{table}[ht]
\centering

\resizebox{0.86\linewidth}{!}{%
\begin{tabular}{c cc ccccc cccc}
\toprule
& \multicolumn{2}{c}{\textbf{Components}} & \multicolumn{5}{c}{\textbf{DW benchmark}} & \multicolumn{4}{c}{\textbf{R2A benchmark}} \\
\cmidrule(lr){2-3}\cmidrule(lr){4-8}\cmidrule(lr){9-12}
\textbf{Method}
& \textbf{DFSVD}& \textbf{ECSN}
& \textbf{NS} & \textbf{DF} & \textbf{DR} & \textbf{NR} & \textbf{Avg.}
& \textbf{Cli.} & \textbf{Com.} & \textbf{Wat.} & \textbf{Avg.}\\
\midrule
Baseline
& \ncmiss & \ncmiss
& 34.4 & 32.0 & 26.0 & 12.4 & 26.2 & 25.7 & 18.9 & 44.5 & 29.7\\
\midrule
\multirow{3}{*}{\textbf{Ours.}} 
& \ncmark & \ncmiss   & 42.9 & 39.1 & 42.2 & 26.2 & 37.6 & 43.4 & 34.5 & 55.1 & 44.3 \\
& \ncmiss  & \ncmark   & 40.2 & 37.3 & 40.7 & 23.9 & 35.6 & 40.8 & 31.9 & 53.6 & 42.1 \\
& \ncmark & \ncmark
& \textbf{43.9} & \textbf{41.6} & \textbf{43.1} & \textbf{26.8} & \textbf{38.9} & \textbf{45.2} & \textbf{37.5} & \textbf{55.7} & \textbf{46.1} \\
\bottomrule
\end{tabular}
}
\caption{Component ablation study on DW and R2A benchmarks with R101. \ncmark: component is included.}
\label{tab:ablation_diverse_weather_components}
\end{table}

\textbf{Ablation study 2:} We conduct ablations on occlusion-aware refinement, ground-truth aware label-safety (GT-ALS), and the maximum blur radius $r_{\max}$ to isolate how spatial modulation, label-safety constraints, and augmentation strength each contribute to the overall performance. First, we analyze the impact of occlusion-aware refinement by ablating three alternatives: no refinement, hard-mask refinement, and the proposed soft-mask refinement. Results in \cref{table:supp_abb} show that both mask-based variants consistently improve performance, highlighting the benefit of modulating augmentation according to object regions. The generally stronger performance of the soft mask indicates that gradual transitions around object boundaries can better accommodate partial occlusion, overlapping objects, and imperfect localization while preserving informative object cues.
\begin{table}[ht]
\centering

\resizebox{0.99\columnwidth}{!}{%
\begin{tabular}{l|l|ccccc|cccc}
\hline
\multicolumn{1}{c|}{\multirow{2}{*}{\textbf{Component}}} & \multicolumn{1}{c|}{\multirow{2}{*}{\textbf{Method}}} & \multicolumn{5}{c|}{\textbf{DW benchmark}}                                     & \multicolumn{4}{c}{\textbf{R2A benchmark}}                    \\
\multicolumn{1}{c|}{}                                    & \multicolumn{1}{c|}{}                                 & \textbf{NS}   & \textbf{DF}   & \textbf{DR}   & \textbf{NR}   & \textbf{Avg.} & \textbf{Cli.} & \textbf{Com.} & \textbf{Wat.} & \textbf{Avg.} \\ \hline
\multirow{3}{*}{Occlusion Aware}                        & W/o refinement                                       & 41.5          & 39.8          & 42.4          & 24.7          & 37.1          & 42.3          & 34.1          & 55.2          & 43.9          \\
                                                        & Hard mask refinement                                 & 43.2          & 40.2          & 43.4          & 26            & 38.2          & 44.2          & 36.8          & 55.6          & 45.5          \\
                                                        & Soft mask refinement                                 & \textbf{43.9} & \textbf{41.6} & \textbf{43.1} & \textbf{26.8} & \textbf{38.9} & \textbf{45.2} & \textbf{37.5} & \textbf{55.7} & \textbf{46.1} \\ \hline
\multirow{2}{*}{GT-ALS}                                 & W/ GT-ALS                                            & \textbf{43.9} & \textbf{41.6} & \textbf{43.1} & \textbf{26.8} & \textbf{38.9} & \textbf{45.2} & \textbf{37.5} & \textbf{55.7} & \textbf{46.1} \\
                                                        & W/o GT-ALS                                           & 41.5          & 40.7          & 41.8          & 24.6          & 37.2          & 43.7          & 35.2          & 54.6          & 44.5          \\ \hline
\multirow{4}{*}{Blur radius}                            & $r_{max}=2$                                                    & 43.1          & 40.2          & 42.8          & 25.3          & 37.9          & 44.6          & 36.9          & 55.6          & 45.7          \\
                                                        & $r_{max}=4$                                                    & 43.4          & 40.8          & 42.6          & 26.2          & 38.3          & 44.2          & 37.1          & 55.3          & 45.5          \\
                                                        & $r_{max}=6$                                                    & \textbf{43.9} & \textbf{41.6} & \textbf{43.1} & \textbf{26.8} & \textbf{38.9} & \textbf{45.2} & \textbf{37.5} & \textbf{55.7} & \textbf{46.1} \\
                                                        & $r_{max}=8$                                                    & 43.6          & 41.3          & 42.3          & 26.6          & 38.5          & 44.8          & 36.5          & 55.1          & 45.5         \\ \hline
\end{tabular}
}
\caption{Ablation studies on DW and R2A using R101. GT-ALS: GT aware label safety. W/: with, W/o: without.}
\label{table:supp_abb}
\end{table}
Second, removing GT aware label-safety consistently degrades performance, confirming that the benefits do not arise from stronger augmentation alone and that constraining the transformation using ground-truth object information is important for maintaining label validity. Finally, the blur-radius ablation further reveals a trade-off between augmentation diversity and object preservation: insufficient blur produces limited appearance variation, whereas overly strong blur begins to suppress task-relevant structures. The strongest overall performance at $r_{\max}=6$ indicates an effective operating point where the method introduces meaningful defocus variation.

\begin{figure}[ht]
\centering
\begin{tikzpicture}

\begin{axis}[
    name=dmplot,
    width=0.9\linewidth,
    height=0.52\linewidth,
    xmin=1.0,
    xmax=3.4,
    ymin=7.0,
    ymax=8.3,
    xlabel={\scriptsize{Class-preserving shift (higher = more diverse)}},
    ylabel={\scriptsize{Class-consistency margin}},
    xtick={1.0,1.5,2.0,2.5,3.0},
    ytick={7.0,7.2,7.4,7.6,7.8,8.0,8.2},
    xticklabel style={
        font=\tiny,
        /pgf/number format/fixed,
        /pgf/number format/precision=1
    },
    yticklabel style={
        font=\tiny,
        /pgf/number format/fixed,
        /pgf/number format/precision=1
    },
    label style={font=\tiny},
    grid=both,
    grid style={
        line width=0.1pt,
        draw=gray!25
    },
    major grid style={
        line width=0.2pt,
        draw=gray!40
    },
    axis lines=box,
    clip=false
]

\addplot[
    dashed,
    very thick,
    blue!70
] coordinates {
    (2.5,7.0)
    (2.5,8.3)
};

\addplot[
    dashed,
    very thick,
    blue!70
] coordinates {
    (1.0,7.7)
    (3.4,7.7)
};

\addplot[
    only marks,
    mark=*,
    mark size=2.6pt,
    draw=blue!85,
    fill=blue!20
] coordinates {
    (1.8,7.2)
};

\addplot[
    only marks,
    mark=*,
    mark size=2.6pt,
    draw=blue!70,
    fill=blue!35
] coordinates {
    (1.3,7.8)
};

\addplot[
    only marks,
    mark=*,
    mark size=2.6pt,
    draw=blue!60,
    fill=blue!50
] coordinates {
    (2.2,8.0)
};

\addplot[
    only marks,
    mark=*,
    mark size=2.6pt,
    draw=red!90,
    fill=red!10
] coordinates {
    (3.1,8.1)
};

\node[
    anchor=north west,
    font=\tiny,
    xshift=2pt,
    yshift=-2pt
] at (axis cs:1.8,7.5) {OA-Mix};

\node[
    anchor=south west,
    font=\tiny,
    xshift=2pt,
    yshift=2pt
] at (axis cs:1.3,7.8) {Div};

\node[
    anchor=south east,
    font=\tiny,
    xshift=-2pt,
    yshift=2pt
] at (axis cs:2.2,7.9) {PhysAug};

\node[
    anchor=south east,
    font=\tiny,
    xshift=-2pt,
    yshift=2pt
] at (axis cs:3.1,8.0) {\textbf{Ours.}};

\end{axis}

\node[
    anchor=north east,
    font=\tiny,
    inner sep=1pt,
    yshift=-1pt
] at (dmplot.south east) {$\times 10^{-5}$};

\node[
    anchor=south east,
    font=\tiny,
    inner sep=1pt,
    xshift=4pt
] at (dmplot.north west) {$\times 10^{-5}$};

\end{tikzpicture}

\caption{Data diversification comparison on DW (R101).}
\label{fig:dm_scatter}
\end{figure}
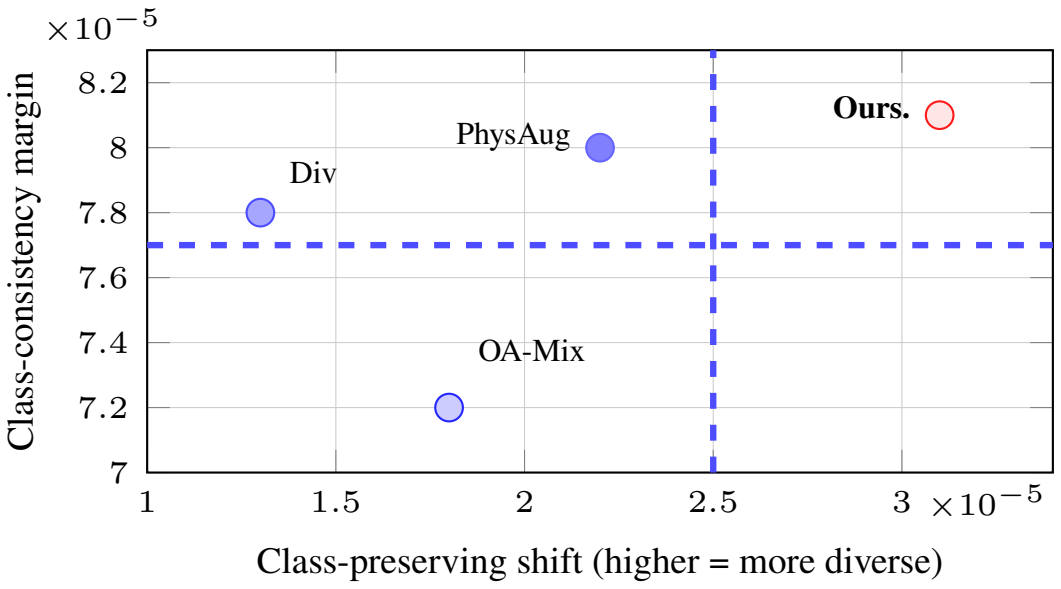
\textbf{Comparison of augmentation-included data diversification:}
We compare how effectively different DGOD augmentations diversify the source data while preserving class identity. Following class-conditional Fr\'echet evaluation \cite{heusel2017gans,benny2021evaluation}, we use frozen DINO instance embeddings \cite{caron2021emerging} to measure the within-class distribution shift and nearest-class separation margin of each method. As shown in \cref{fig:dm_scatter}, our method produces the strongest feature-space diversification while maintaining a positive separation margin, indicating limited cross-class leakage. In comparison, OA-Mix and Div introduce more conservative variations, while PhysAug increases the distribution shift but remains below our method. These results highlight a stronger balance between data diversification and class consistency for our augmentation.

\begin{table}[ht]
\centering

\resizebox{\columnwidth}{!}{%
\begin{tabular}{llccc}
\toprule
\textbf{Category} 
& \textbf{Method} 
& \textbf{Avg. mAP} 
& \textbf{Train Mem. (GB)} 
& \textbf{Train Time (s)} \\
\midrule
\multirow{2}{*}{Proposed pipeline}
& With GT depth    & \textbf{27.1} & 56.6 & 332 \\
& Without GT depth & 26.4          & 35.6 & 234 \\
\bottomrule
\end{tabular}%
}
\caption{Applicability of the proposed pipeline with and without annotated depth on Cityscapes-C (R50).}
\label{tab:depth_augmentation}
\end{table}
\textbf{Applicability with depth information:}
Although DFSVD is designed for settings without depth information, the proposed pipeline can also exploit annotated depth when available. Among the three benchmarks considered, only Cityscapes-C provides depth annotations for the source training set; we therefore use these maps as \(Z\) in \cref{eq:coc_depth} to construct a depth-guided variant. As shown in \cref{tab:depth_augmentation}, depth guidance yields only a marginal improvement in average mAP while substantially increasing training memory and time. This result indicates that the pipeline is applicable to both depth-free and depth-guided settings, with the depth-free formulation offering a more favorable balance of performance, efficiency, and dataset applicability.

\begin{table}[ht]
\centering

\resizebox{\columnwidth}{!}{%
\begin{tabular}{l|l|ccc}
\hline
\multicolumn{1}{c|}{\textbf{Detector}} & \multicolumn{1}{c|}{\textbf{Method}} & \textbf{DW} & \textbf{R2A} & \textbf{C2C} \\ \hline
\multirow{4}{*}{FCOS \cite{fcos}}                   & Baseline & 25.2 & 28.0 & 13.8 \\
                                        & $^\triangleright$Div \cite{divalign}                                  & -           & 35.2         & -            \\  
                                        & $^\triangleright$DivAlign \cite{divalign}                            & -           & 41.2         & -            \\  
                                        & \multicolumn{1}{c|}{\textbf{Ours.}}                                 & 38.6        & 44.8         & 25.5         \\ \hline
\multirow{3}{*}{YOLOv3 \cite{yolov3}}                 & Baseline & 24.7 & 26.9 & 12.4 \\
                                        & $^\triangleleft$OADG \cite{oadg}                                 & -           & -            & 15.6         \\ 
                                        & \multicolumn{1}{c|}{\textbf{Ours.}}                                 & 37.2        & 38.9         & 20.1         \\ \hline
\end{tabular}
}
\caption{Generalization comparison across different detectors. $^\triangleright$: results are taken directly from \cite{divalign}. $^\triangleleft$: results are taken directly from \cite{oadg}.}
\label{tab:other_det}
\end{table}
\textbf{Generalization across detectors:} Most DGOD studies primarily evaluate Faster R-CNN, while only a few report results with detectors such as FCOS and YOLOv3. Beyond the Faster R-CNN and VisionTransformer based settings evaluated above, including DINO and SAM, we further apply our method to FCOS and YOLOv3. As shown in \cref{tab:other_det}, our method consistently improves performance across diverse detector architectures, demonstrating its broad applicability beyond a specific detection framework.

\begin{table}[ht]
\centering

\resizebox{\columnwidth}{!}{%
\begin{tabular}{|l|c|c|ccc|}
\hline
\multicolumn{1}{|c|}{\textbf{Method}} & \textbf{Aug-only} & \textbf{Train GPU Mem. (GB)} & \multicolumn{3}{c|}{\textbf{Training time (s)}}                                 \\ \hline
OA-Mix                                &  \ncmark                 & $33_{\mathit{\pm 0.2}}$                           & \multicolumn{3}{c|}{$1354_{\mathit{\pm 4}}$}                                                       \\ \hline
Div                                   &   \ncmark                & $33_{\mathit{\pm 0.2}}$                           & \multicolumn{3}{c|}{$1288_{\mathit{\pm 2}}$}                                                       \\ \hline
PhysAug                               &    \ncmark               & $33_{\mathit{\pm 0.2}}$                           & \multicolumn{3}{c|}{$1697_{\mathit{\pm 2}}$}                                                       \\ \hline
CLIP Gap                              &     \nxmark              & $72_{\mathit{\pm 0.8}}$                           & \multicolumn{3}{c|}{$2776_{\mathit{\pm 8}}$}                                                       \\ \hline
OADG                                  &    \nxmark               & $65_{\mathit{\pm 0.1}}$                           & \multicolumn{3}{c|}{$1542_{\mathit{\pm 5}}$}                                                       \\ \hline
DivAlign                              &    \nxmark               & $68_{\mathit{\pm 0.1}}$                           & \multicolumn{3}{c|}{$1792_{\mathit{\pm 5}}$}                                                       \\ \hline
\multirow{2}{*}{\textbf{Ours.}}                 & \multirow{2}{*}{\ncmark} & \multirow{2}{*}{$33_{\mathit{\pm 0.2}}$}          & \multicolumn{3}{c|}{$2117_{\mathit{\pm 8}}$}                                                       \\ \cline{4-6} 
                                      &                   &                              & \multicolumn{1}{c|}{\textit{DFVSD: $346_{\mathit{\pm 2}}$}} & \multicolumn{1}{c|}{\textit{Other: $183_{\mathit{\pm 2}}$}} & \textit{Train: $1588_{\mathit{\pm 4}}$} \\ \hline
\end{tabular}
}
 \caption{Computational cost analysis on DW using R101.}
\label{table:r_cost}
\end{table}

\subsection{Limitation analysis} 
Despite our method is effective on DGOD tasks, it still has several limitations, as discussed below.

\textbf{Condition-dependent effectiveness:}
The broad range of unseen conditions covered by Cityscapes-C in \cref{table:corruption} provides a comprehensive evaluation setting that helps reveal a practical limitation in the applicability of our method: it does not consistently outperform competing DGOD methods across the Weather and Digital categories. Digital corruptions are introduced mainly through post-capture processing and therefore fall outside the modeled camera acquisition chain, while complex weather effects may be better captured by VLM- or diffusion-based methods that exploit broader appearance priors learned from large-scale data. In contrast, our physics-based pipeline is more effective for domain shifts that fall within its modeled image-formation scope, where the generated variations are grounded in the underlying camera acquisition process. This observation highlights that our method is particularly suitable for applications in which domain variation is primarily caused by changes in cameras, sensors, focus, or acquisition conditions, rather than by digital manipulation or highly complex weather phenomena.

\textbf{Computational overhead:}
\Cref{table:r_cost} reports the training memory and time on the DW benchmark, which contains the largest training set among the three benchmarks. Our method requires substantially less memory than VLM-based approaches such as CLIP Gap and remains comparable to other DGOD methods. However, it incurs a longer training time than conventional augmentation baselines. The component-wise analysis attributes most of this overhead to DFSVD, which applies spatially varying convolution to model locally varying optical integration. Its computational cost therefore grows with the image resolution and blur-kernel size. This overhead represents the main efficiency limitation of our method, although it is confined to training and introduces no additional modules or computation during inference.

\section{Conclusion}
\label{sec:conclusion}
This work addresses single-source domain generalization for object detection by shifting augmentation from independent rendered-image transformations to the forward camera acquisition process. We introduce an imaging pipeline that jointly models spatially varying optical integration and exposure-conditioned sensor acquisition through DFSVD and ECSN, without requiring depth information. Experiments across three DGOD benchmarks show consistent improvements under diverse unseen conditions, indicating that modeling the camera acquisition process provides an effective way to enrich source-domain variation and improve out-of-domain robustness. The results highlight that preserving the dependencies within image formation provides an effective direction for improving DGOD robustness without modifying the detector or introducing additional inference cost.

\section*{Acknowledgments}
This work was supported by Basic Research Fund within the framework of the LEARN project with project id 53373. The authors gratefully acknowledge the support of the University of Antwerp in conducting this research.

\bibliography{aaai2027}


\section*{Summary of Technical Supplement}

The contents of this technical supplement are organized as below:
\begin{itemize}
\item \cref{sec:supp_method} provides additional information details of our method.
\item \cref{sec:supp_more_analysis} provides details of experiment such as dataset and hyperparameter settings.
\item \cref{sec:supp_classwise} mainly reports class-wise performance of the compared methods on the benchmarks used in the main paper, and the qualitative results.
\end{itemize}

\section{More details of our method} \label{sec:supp_method}
In this section, we mainly provide more detail of our proposed depth-free space-variant defocus.

\subsection{Thin-lens motivation and details of depth-free blur-radius field}
\textbf{Thin-lens background.}
A camera lens maps a 3D scene point to the sensor plane. Under the thin-lens model, if an object at distance $s$ from the lens is perfectly focused, its image is formed at distance $s'$ behind the lens, satisfying
\begin{equation}
\frac{1}{f}=\frac{1}{s}+\frac{1}{s'},
\qquad\Longrightarrow\qquad
s'=\frac{fs}{s-f}
\label{eq:supp_thinlens_basic}
\end{equation}
where $f$ is the focal length. Suppose the camera is focused at distance $s_f$. Then the sensor is placed at the corresponding image distance
\begin{equation}
s_f'=\frac{f s_f}{s_f-f}
\label{eq:supp_focus_plane}
\end{equation}
Now consider a point whose true depth is $s\neq s_f$. Its ideal image would form at $s'$, not at the sensor plane $s_f'$. Because the sensor is displaced relative to that point, the point is no longer recorded as a sharp point but as a finite blur disk. Let $N$ denote the f-number. Then the aperture diameter is
\begin{equation}
A=\frac{f}{N}
\label{eq:supp_aperture}
\end{equation}
By similar triangles, the diameter of the blur circle on the sensor is
\begin{equation}
c_{\mathrm{sensor}}(s)
=
A\,\frac{|s'-s_f'|}{s'}
\label{eq:supp_coc_simtri}
\end{equation}
Substituting \cref{eq:supp_thinlens_basic,eq:supp_focus_plane,eq:supp_aperture} yields
\begin{equation}
c_{\mathrm{sensor}}(s)
=
\frac{f^2}{N}\,
\frac{|s_f-s|}{s\,(s_f-f)}
\label{eq:supp_coc_sensor_closed}
\end{equation}
Finally, if $p$ is the pixel pitch (sensor length per pixel), the circle-of-confusion diameter in pixels is
\begin{equation}
c_{\mathrm{px}}(s)
=
\frac{c_{\mathrm{sensor}}(s)}{p}
=
\underbrace{\frac{f^2}{N\,p\,(s_f-f)}}_{\kappa}
\cdot
\frac{|s_f-s|}{s}
\label{eq:supp_coc_px}
\end{equation}
Writing the scene depth at image location $x$ as $Z(x)$ gives
\begin{equation}
c_{\mathrm{px}}(x)
=
\kappa \,\frac{|s_f-Z(x)|}{Z(x)}
\label{eq:supp_coc_depth}
\end{equation}
Hence the corresponding blur radius is
\begin{equation}
r_{\mathrm{TL}}(x)
=
\frac{1}{2}\,c_{\mathrm{px}}(x)
=
\frac{1}{2}\,\kappa\, g^\star(x),
\qquad
g^\star(x):=\frac{|s_f-Z(x)|}{Z(x)}
\label{eq:supp_true_radius}
\end{equation}
Therefore, under thin-lens optics, the entire spatially varying defocus pattern is governed by the scalar field
\begin{equation}
g^\star(x)=\frac{|s_f-Z(x)|}{Z(x)}
\label{eq:supp_gstar}
\end{equation}
When depth is available, this provides a direct way to compute a depth-guided blur map. In practice, however, many widely used object detection datasets provide only RGB images and bounding-box annotations, without dense depth information. This makes direct depth-dependent defocus simulation difficult to apply in standard detection settings. Although depth could in principle be estimated using monocular depth models or additional sensors, doing so introduces extra computational cost and potential estimation errors, which may limit scalability in large-scale training. To avoid these limitations, our formulation instead generates a spatially varying blur field directly from image-space structure and bounding-box cues, without requiring explicit depth.

\textbf{Smoothness and space-variance of the thin-lens field.}
The thin-lens factor $g^\star(x)$ is depth-dependent, but it is also typically spatially smooth away from strong depth discontinuities. This can be shown directly.
\paragraph{Lemma 1 (smoothness of the thin-lens defocus factor).}
Assume $Z:\Omega\to(0,\infty)$ is differentiable and bounded below by $Z(x)\ge z_{\min}>0$. Then $g^\star(x)=|s_f-Z(x)|/Z(x)$ is differentiable wherever $Z(x)\neq s_f$, and
\begin{equation}
\|\nabla g^\star(x)\|_2
=
\frac{s_f}{Z(x)^2}\,\|\nabla Z(x)\|_2
\;\le\;
\frac{s_f}{z_{\min}^2}\,\|\nabla Z(x)\|_2
\label{eq:supp_grad_bound}
\end{equation}

\paragraph{Proof.}
Define the scalar function
\[
\phi(z)=\frac{|s_f-z|}{z},\qquad z>0
\]
For $z<s_f$,
\[
\phi(z)=\frac{s_f-z}{z}=\frac{s_f}{z}-1,
\qquad
\phi'(z)=-\frac{s_f}{z^2}
\]
For $z>s_f$,
\[
\phi(z)=\frac{z-s_f}{z}=1-\frac{s_f}{z},
\qquad
\phi'(z)=\frac{s_f}{z^2}
\]
Hence in either case,
\[
|\phi'(z)|=\frac{s_f}{z^2}
\]
Applying the chain rule to $g^\star(x)=\phi(Z(x))$ gives
\[
\nabla g^\star(x)=\phi'(Z(x))\,\nabla Z(x)
\]
and therefore
\begin{align}
\|\nabla g^\star(x)\|_2
&= |\phi'(Z(x))|\,\|\nabla Z(x)\|_2 \nonumber \\
&= \frac{s_f}{Z(x)^2}\,\|\nabla Z(x)\|_2 
\le \frac{s_f}{z_{\min}^2}\,\|\nabla Z(x)\|_2
\end{align}
which proves the claim.
This lemma formalizes an important intuition: whenever depth varies gradually, the corresponding thin-lens defocus factor also varies gradually. Thus, the physically meaningful blur field is not arbitrary high-frequency noise, but rather a low-frequency, space-variant field, with sharper changes arising mainly near depth discontinuities. This observation motivates our choice to model depth-free defocus using a smooth spatial field rather than independent pixel-wise perturbations.
Given the thin-lens blur-radius field $r_{\mathrm{TL}}(x)$, let $m(x)>0$ be an arbitrary positive smooth prior. We then define the residual field
\begin{equation}
q^\star(x)
:=
\frac{g^\star(x)}{m(x)}
\label{eq:supp_exact_residual}
\end{equation}
so that the thin-lens radius field in \cref{eq:supp_true_radius} can be rewritten exactly as
\begin{equation}
r_{\mathrm{TL}}(x)
=
\frac{1}{2}\,\kappa\, m(x)\, q^\star(x)
\label{eq:supp_exact_factorization}
\end{equation}

This shows that the multiplicative form used in DFSVD is not ad hoc: the physically derived thin-lens blur field always admits a decomposition into a deterministic spatial prior $m(x)$ and a residual factor $q^\star(x)$. The practical challenge is that $q^\star(x)$ is unknown because the underlying depth $Z(x)$ is unknown.

\textbf{Physical motivation of the radial prior.}
From thin-lens optics (\cref{eq:supp_gstar}), the defocus factor can be written as
\begin{equation}
g^\star(x)=\frac{|s_f-Z(x)|}{Z(x)}=s_f\left|\frac{1}{Z(x)}-\frac{1}{s_f}\right|
\label{eq:supp_gstar_inverse}
\end{equation}
Given the depth $Z_0$ at the image center and the normalized radial distance $\rho=\rho(x)$ of the main paper, we parameterize the inverse-depth profile using the radial power law
\begin{equation}
\frac{1}{Z(\rho)}=\frac{1}{Z_0}+b\,\rho^{p}
\label{eq:supp_inverse_depth_powerlaw}
\end{equation}
where $p$ denotes the radial exponent of the main paper. Let $d_0=1/Z_0-1/s_f$. For $d_0\neq0$, $b/d_0>0$, and positive scene depth, substituting \cref{eq:supp_inverse_depth_powerlaw} into \cref{eq:supp_gstar_inverse} gives
\begin{equation}
g^\star(\rho)=s_f\,|d_0+b\rho^{p}|=s_f\,|d_0|\left[1+\frac{b}{d_0}\,\rho^{p}\right]
\end{equation}
since $1+(b/d_0)\rho^{p}>0$. Defining $g_0=s_f|d_0|$ and $\gamma=b/d_0$ yields
\begin{equation}
r_{\mathrm{TL}}(\rho)=\frac{1}{2}\,\kappa\,g_0\left(1+\gamma\rho^{p}\right)
\label{eq:supp_radial_tl}
\end{equation}
Accordingly, we adopt the radial prior $m(x)=1+\gamma\rho(x)^{p}$ in DFSVD (\cref{eq:m-radial}). Under this profile, the residual $q^\star=g^\star/m=g_0$ is constant, and deviations of the actual scene depth from the radial profile are captured by the stochastic field $s(x)$. This establishes a direct physical motivation for the adopted radial form, beyond the general expressiveness of the multiplicative parameterization.

\paragraph{Proposition 1 (smooth approximation of the thin-lens blur field).}
Let
\begin{equation}
r_{\mathrm{TL}}(x)=\frac{1}{2}\,\kappa\,g^\star(x)
\end{equation}
be the thin-lens blur-radius field on a compact image domain $\Omega\subset\mathbb{R}^2$, and let $m:\Omega\to(0,\infty)$ be a fixed continuous optical prior. 
Assume $q^\star$ is uniformly continuous on $\Omega$. Then, for every $\varepsilon>0$, there exists a smooth function $s_\varepsilon\in C^\infty(\Omega)$ such that
\begin{equation}
\sup_{x\in\Omega}
\left|
r_{\mathrm{TL}}(x)-\frac{1}{2}\,\kappa\,m(x)\,s_\varepsilon(x)
\right|
<\varepsilon
\label{eq:supp_uniform_approx_strong}
\end{equation}
Moreover, if $q^\star$ is $L$-Lipschitz and $m_{\max}:=\sup_{x\in\Omega} m(x)$, then one may choose $s_\delta$ such that
\begin{equation}
\sup_{x\in\Omega}
\left|
r_{\mathrm{TL}}(x)-\frac{1}{2}\,\kappa\,m(x)\,s_\delta(x)
\right|
\le
\frac{1}{2}\,\kappa\,m_{\max}\,L\,C\,\delta
\label{eq:supp_rate_bound}
\end{equation}
where $\delta>0$ is a smoothing scale and $C=\int_{\mathbb{R}^2}\|u\|_2\,\phi(u)\,du$ is a finite constant depending only on the chosen mollifier $\phi$.

\paragraph{Proof.}
Since $\Omega$ is compact and $q^\star$ is uniformly continuous, extend $q^\star$ to a continuous function on an open neighborhood of $\Omega$ (by a standard extension theorem, or by taking a slightly larger domain in practice). Let $\phi\in C_c^\infty(\mathbb{R}^2)$ be a standard mollifier with $\phi\ge 0$ and $\int \phi(u)\,du=1$, and define
\begin{equation}
\phi_\delta(u)=\delta^{-2}\phi(u/\delta),
\qquad
s_\delta(x)=(\phi_\delta * q^\star)(x)
\end{equation}
Then $s_\delta\in C^\infty(\Omega)$ for every $\delta>0$, and by the classical mollifier approximation theorem \cite{evans_pde}, we have:
\begin{equation}
\sup_{x\in\Omega}|s_\delta(x)-q^\star(x)|\to 0
\qquad\text{as }\delta\to 0
\label{eq:supp_mollifier_conv}
\end{equation}
Hence, for any $\varepsilon>0$, there exists $\delta_\varepsilon>0$ such that
\begin{equation}
\sup_{x\in\Omega}|s_{\delta_\varepsilon}(x)-q^\star(x)|
<
\frac{2\varepsilon}{\kappa\,m_{\max}}
\label{eq:supp_choose_delta}
\end{equation}
Using the exact factorization \cref{eq:supp_exact_factorization},
we obtain:
\begin{align}
&\left|
r_{\mathrm{TL}}(x)
-\frac{1}{2}\kappa m(x)s_{\delta_\varepsilon}(x)
\right|
\notag\\
&\quad=
\frac{1}{2}\kappa m(x)
\left|q^\star(x)-s_{\delta_\varepsilon}(x)\right|
\notag\\
&\quad\le
\frac{1}{2}\kappa m_{\max}
\sup_{y\in\Omega}
\left|q^\star(y)-s_{\delta_\varepsilon}(y)\right|
\notag\\
&\quad<\varepsilon.
\end{align}
Taking the supremum over $x\in\Omega$ proves \cref{eq:supp_uniform_approx_strong}. In addition, $q^\star$ is $L$-Lipschitz, then
\begin{align}
|s_\delta(x)-q^\star(x)|
&=
\left|
\int_{\mathbb{R}^2}\phi_\delta(u)\bigl(q^\star(x-u)-q^\star(x)\bigr)\,du
\right| \\
&\le
\int_{\mathbb{R}^2}\phi_\delta(u)\,L\|u\|_2\,du \\
&=
L\delta \int_{\mathbb{R}^2}\|v\|_2\,\phi(v)\,dv
=
L C \delta
\end{align}
Therefore,
\begin{equation}
\sup_{x\in\Omega}
\left|
r_{\mathrm{TL}}(x)-\frac{1}{2}\,\kappa\,m(x)\,s_\delta(x)
\right|
\le
\frac{1}{2}\,\kappa\,m_{\max}\,L\,C\,\delta
\end{equation}
which proves \cref{eq:supp_rate_bound}.

The proposition is important because it makes explicit that the DFSVD parameterization is consistent with the thin-lens model at the level of functional form. Equivalently, depth-free defocus synthesis can be formulated as approximating the unknown residual field $q^\star(x)$ after specifying a smooth optical prior $m(x)$. Furthermore, by \cref{eq:supp_grad_bound}, $g^\star(x)$ is smooth whenever depth is smooth. Since $m(x)$ is also smooth and strictly positive, the residual $q^\star(x)$ inherits the same low-frequency character away from strong occlusion boundaries. This provides a principled reason to model $q^\star(x)$ not as i.i.d.\ noise, but as a smooth stochastic field. Accordingly, we sample $s(x)$ from a Gaussian random field (GRF) with squared-exponential covariance
\begin{equation}
\mathrm{Cov}[G(x),G(y)]
=
\exp\!\left(
-\frac{\|x-y\|_2^2}{2\ell^2}
\right)
\label{eq:supp_se_kernel}
\end{equation}
followed by normalization. The parameter $\ell$ controls the spatial correlation length, and therefore directly controls the smoothness scale of the synthesized blur pattern. 
Under this view, the DFSVD blur-radius field
\begin{equation}
r(x) \;=\; \mathrm{clip}\!\left(\tfrac{1}{2}\,\kappa\, m(x)\, s(x),\; 0,\; r_{\max}\right)
\end{equation}
serves as a depth-free approximation to the latent thin-lens blur field, with clipping used to impose a practical cap on blur strength for stable augmentation and label preservation. This makes the method well suited to large-scale object detection datasets, where depth is typically unavailable and computational efficiency is important. Note that this connection to thin-lens optics is made at the level of the spatially varying blur-strength field; the local PSF shape used in implementation may still be chosen pragmatically for stable and efficient augmentation.


\paragraph{Proposition 2 (GRF approximation of thin-lens defocus).}
Under the assumptions of Proposition~1 with $q^\star$ being $L$-Lipschitz, let $H$ be a GRF on $\Omega$ with the squared-exponential covariance in \cref{eq:supp_se_kernel}, and let
\begin{equation}
r_G(x)=\frac{1}{2}\,\kappa\,m(x)\,H(x)
\label{eq:supp_grf_radius}
\end{equation}
be the corresponding depth-free blur field following \cref{eq:r_depthfree}. Then, for every $\delta>0$ and $\eta>0$, with positive probability,
\begin{equation}
\|r_{\mathrm{TL}}-r_G\|_\infty<\frac{1}{2}\,\kappa\,m_{\max}\,(LC\delta+\eta)
\label{eq:supp_grf_bound}
\end{equation}

\paragraph{Proof.}
The squared-exponential kernel is universal, so its reproducing kernel Hilbert space is dense in $C(\Omega)$. By the full-support property of GRFs \cite{vaart2008rkhs}, the support of the law of $H$ in $(C(\Omega),\|\cdot\|_\infty)$ is the closure of this space, i.e., all of $C(\Omega)$. Hence, for the smooth function $s_\delta$ of Proposition~1, realizations satisfying $\|H-s_\delta\|_\infty<\eta$ occur with positive probability. On this event, together with Proposition~1,
\begin{equation}
\|q^\star-H\|_\infty\le\|q^\star-s_\delta\|_\infty+\|s_\delta-H\|_\infty<LC\delta+\eta
\end{equation}
where $LC\delta$ is the smooth-approximation bound from Proposition~1 and $\eta$ is an arbitrarily small GRF approximation error. Consequently,
\begin{equation}
\|r_{\mathrm{TL}}-r_G\|_\infty
\le\frac{1}{2}\,\kappa\,m_{\max}\,\|q^\star-H\|_\infty
<\frac{1}{2}\,\kappa\,m_{\max}\,(LC\delta+\eta)
\end{equation}
which proves \cref{eq:supp_grf_bound}.

This proves that GRF realizations can approximate the true thin-lens defocus field with arbitrarily small error and positive probability. Since clipping is $1$-Lipschitz, the same bound holds for the clipped field whenever $r_{\mathrm{TL}}$ takes values in $[0,r_{\max}]$. Moreover, DFSVD uses the min--max normalized field $s=(H-\min H)/(\max H-\min H)$. Applying Proposition~2 to the normalized thin-lens profile $\tilde q=(q^\star-\min q^\star)/(\max q^\star-\min q^\star)$ of a non-constant $q^\star$ in place of $q^\star$, whenever $\|H-\tilde q\|_\infty<\eta<1/2$, we have $|\min H|<\eta$ and $|\max H-1|<\eta$, so that
\begin{equation}
\|s-\tilde q\|_\infty<\frac{4\eta}{1-2\eta}
\end{equation}
Therefore, the normalized GRF realizations used in DFSVD approximate normalized thin-lens defocus profiles with arbitrarily small error and positive probability, while the overall blur amplitude is controlled by the sampled $\kappa$. 
\subsection{Details of occlusion-aware refinement}

Given the set of ground-truth bounding boxes
\(\{b_i\}_{i=1}^{N}\), we construct soft spatial masks that localize
the refinement around annotated objects while avoiding sharp
transitions at box boundaries. Let
\(b_i=(x_i^{-},y_i^{-},x_i^{+},y_i^{+})\), with width \(w_i\) and
height \(h_i\). The dilated support region is defined as
\begin{equation}
\tilde b_i
=
\left[
x_i^{-}-\delta w_i,\,
y_i^{-}-\delta h_i,\,
x_i^{+}+\delta w_i,\,
y_i^{+}+\delta h_i
\right]\cap\Omega
\label{eq:dilated_box}
\end{equation}
where \(\delta\) is the box-dilation ratio and \(\Omega\) is the image
domain.

For each object, we define a soft mask \(M_i(x)\in[0,1]\) as
\begin{equation}
M_i(x)=
\begin{cases}
1,
& x\in b_i,\\[4pt]
\exp\!\left(
-\dfrac{d(x,\partial b_i)^2}
{2\sigma_{\mathrm{mask},i}^{2}}
\right),
& x\in\tilde b_i\setminus b_i,\\[8pt]
0,
& x\notin\tilde b_i
\end{cases}
\label{eq:soft_mask_boundary}
\end{equation}
where \(\partial b_i\) denotes the boundary of \(b_i\), and
\(d(x,\partial b_i)\) is the Euclidean distance from \(x\) to that
boundary. The parameter \(\sigma_{\mathrm{mask},i}\) controls the
smoothness of the transition between the object and background
regions.

To define the background mask and the compositing weights, we first
aggregate the object masks as
\begin{equation}
M_{\mathrm{obj}}(x)
=
\max_{1\leq i\leq N} M_i(x),
\qquad
S(x)
=
\sum_{i=1}^{N} M_i(x)
\label{eq:object_mask_aggregation}
\end{equation}
The background mask is then
\begin{equation}
M_0(x)=1-M_{\mathrm{obj}}(x).
\label{eq:background_mask}
\end{equation}
We use the background mask directly as its compositing weight
\begin{equation}
\alpha_0(x)=M_0(x)
\end{equation}
and distribute the total object contribution among the active object
masks according to their relative support:
\begin{equation}
\alpha_i(x)
=
\begin{cases}
\displaystyle
M_{\mathrm{obj}}(x)
\frac{M_i(x)}{S(x)},
& S(x)>0,\\[10pt]
0,
& S(x)=0,
\end{cases}
\qquad i=1,\ldots,N
\label{eq:object_compositing_weights}
\end{equation}
This construction satisfies
\begin{equation}
\sum_{i=0}^{N}\alpha_i(x)=1
\end{equation}
at every pixel. Outside all dilated boxes,
\(\alpha_0(x)=1\). For a pixel covered by a single object mask, its
object contribution follows that mask directly. When multiple
dilated boxes overlap, their combined object contribution is bounded
by \(M_{\mathrm{obj}}(x)\) and is divided among the corresponding
objects in proportion to their mask values. This provides a
deterministic and order-independent treatment of overlapping boxes
without requiring instance segmentation or depth ordering.

For completeness, the region-wise normalized filtering in the main
paper can be equivalently written as
\begin{equation}
D_i(x)
=
\int_{\Omega}
M_i(x+z)h_x(z)\,dz,
\qquad i=0,\ldots,N
\end{equation}
and
\begin{equation}
\bar{\mathbf{J}}_i(x)
=
\frac{
\displaystyle
\int_{\Omega}
\mathbf{J}(x+z)M_i(x+z)h_x(z)\,dz
}{
D_i(x)
}
\label{eq:masked_normalized_filter_supp}
\end{equation}
The independently filtered regions
are finally combined according to
\begin{equation}
\bar{\mathbf{J}}(x)
=
\sum_{i=0}^{N}
\alpha_i(x)\bar{\mathbf{J}}_i(x)
\end{equation}
as defined in the main paper. Thus, the masks determine which
radiance samples contribute to each region-wise filtering operation,
whereas \(\alpha_i(x)\) determines how the resulting object and
background estimates are recombined at each output pixel.

\subsection{Difference from existing DGOD augmentation strategies}
\begin{table*}[t]
    \centering
    \caption{
    Comparison of the training-time augmentation and domain-diversification
    strategies used by representative single-domain generalized object
    detection methods. Standard detector preprocessing is omitted unless it
    forms part of the reported method.
    }
    \label{tab:dgod_augmentation}
    \footnotesize
    \setlength{\tabcolsep}{5pt}
    \renewcommand{\arraystretch}{1.12}
    \begin{tabularx}{\textwidth}{
        @{}
        >{\raggedright\arraybackslash}p{0.20\textwidth}
        Y
        @{}
    }
        \toprule
        \textbf{DGOD method}
        & \textbf{Augmentation or domain-diversification strategy} \\
        \midrule

        SRCD (TNNLS'25)
        & Texture-based self-augmentation. Weak and strong views are
        constructed by mixing the Fourier amplitude spectra of the image and
        a texture-rich local patch selected using GLCM-based texture
        statistics. \\

        CLIP Gap (CVPR'23) / PDOC (CVPR'24)
        & CLIP-guided semantic feature augmentation using textual domain
        prompts that combine time-of-day and weather concepts, such as
        day, evening, or night with snow, fog, cloudy weather, rain, or
        storms. \\

        VLTDet (ACCV'24)
        & Standard detector augmentations consisting of Mosaic,
        RandomAffine, MixUp, and RandomFlip, together with RandAugment
        using color-space transformations. PixMix and PASTA are additionally
        examined as alternative augmentation strategies. \\

        OA-DG / OA-Mix (AAAI'24)
        & Color and spatial transformations are independently applied to
        foreground objects, background regions, and randomly selected
        regions. The transformed and original images are then combined using
        saliency-guided object-aware mixing. \\

        UFR (CVPR'24)
        & Global--Local Transformation: Fourier-domain band-pass
        randomization is applied globally, while SAM-guided local regions
        undergo Gaussian blur, color jitter, random erasing, or grayscale
        conversion. The global and local views are subsequently fused. \\

        Div (CVPR'24) / DivAlign (CVPR'24)
        & Diversification pool consisting of noise
        (Gaussian, shot, impulse, and speckle), blur
        (Gaussian, motion, glass, and defocus), digital transformations
        (brightness, contrast, saturation, JPEG compression, pixelation,
        and elastic transformation), and Fourier transformations
        (phase scaling and high-pass filtering). \\

        PhysAug (AAAI'25)
        & Physics-guided frequency augmentation consisting of low-frequency
        filtering for global non-uniform illumination and random Fourier-basis
        projection for particle-induced local occlusion. \\

        VLM-DGOD (ACM MM'25)
        & Random color-space and frequency-domain transformations are used to
        construct clean and augmented region pairs for vision--language
        knowledge interaction. \\

        GDD (CVPR'25) / Boost (ICCV'25)
        & Strong color transformations
        (color jitter, contrast, equalization, and sharpness), spatial
        transformations (rotation, shear, and translation), and domain-level
        transformations based on FDA, histogram matching, and
        pixel-distribution matching between source images. \\

        Bridge (CVPR'26)
        & RandomResize, RandomCrop, RandomFlip, RandColor, RandomErasing,
        and Fourier Domain Adaptation (FDA). \\

        \midrule

        \textbf{Ours}
        & \textbf{Forward camera-formation augmentation, jointly modeling spatially varying optical defocus and
        exposure-conditioned sensor noise in the ISP domain.} \\

        \bottomrule
    \end{tabularx}
\end{table*}
\Cref{tab:dgod_augmentation} summarizes the explicit training-time augmentation and domain-diversification strategies employed by representative S-DGOD methods. Existing approaches generally diversify the source domain through semantic feature perturbation, generic color and spatial transformations, predefined corruption pools, or frequency-domain manipulation. For example, CLIP Gap and PDOC inject domain information through textual prompts and feature modulation, whereas OA-DG, DivAlign, GDD, and Boost construct augmented views using combinations of color, spatial, digital, and cross-image transformations. SRCD, UFR, PhysAug, and VLM-DGOD further exploit frequency-domain operations to alter texture, illumination, or local appearance. It is also worth noting that Div and DivAlign share the same diversification pool, while GDD and Boost employ the same domain-augmentation policy; their principal differences lie in the subsequent learning or alignment objectives. In contrast, our method generates augmented images through the forward camera-formation process, where DFSVD models spatially varying optical integration and ECSN samples sensor measurements conditioned on the resulting exposure. This distinguishes our method from approaches that independently apply predefined transformations to rendered images or intermediate features.

\subsection{Relation to camera-based augmentation methods}
\label{sec:supp_camera_aug}
Beyond S-DGOD, camera-based augmentation has also been explored for visual learning. Carlson et al.~\cite{carlson2018modeling} simulate camera effects for synthetic-to-real detection, including spatially invariant blur and shot noise. Rawgment~\cite{yoshimura2023rawgment} augments RAW images before the ISP while accounting for the noise changes induced by image transformations. Unlike \cite{carlson2018modeling}, our DFSVD generates depth-free, spatially varying defocus with box-aware severity control. Unlike \cite{yoshimura2023rawgment}, which maintains noise consistency under RAW-domain transformations, our ECSN generates sensor noise based on the defocus-modified optical signal and the exposure conditions. The key novelty of our method is thus the physically motivated coupling of spatially varying defocus and its resulting photon noise, specifically designed for S-DGOD without requiring depth maps or calibrated RAW inputs. A quantitative comparison with Rawgment is reported in \cref{tab:coupling_counterparts} of the main paper.


\section{More details of experiment} \label{sec:supp_more_analysis}
\subsection{More details of datasets}
Similar to many existing DGOD methods \cite{multi_dgod_iccv21,diffusion_dgod,divalign,physaug_dgod,oadg,gnas_dgod,clipthegap,srcd}, we employ Diverse Weather \cite{single_dgod}, CityScapes-C \cite{corruption}, and Real to Artistic \cite{divalign} which are common DGOD benchmarks for evaluating DGOD methods. The details of these benchmarks are as below:

\textbf{\textit{Diverse Weather:}} Proposed by \cite{single_dgod}, Diverse Weather is a widely used DGOD benchmark constructed from BDD100K \cite{bdd100k}, Foggy Cityscapes \cite{foggy_cityscape}, and Adverse Weather \cite{adverse_weather}. It targets robustness to weather and illumination shifts by providing five related splits. We train and validate in-domain on the Daytime Clear split (19,395 training images; 8,313 in-domain validation images), and test generalization on the remaining four splits: Night Sunny (26,158 images), Daytime Foggy (3,775 images), Night Rainy (2,494 images), and Dusk Rainy (3,501 images).

\textbf{\textit{Real to Artistic:}} This benchmark measures transfer from real-world imagery to artistic styles using four datasets. Following \cite{divalign}, we train on the combination of VOC2007 and VOC2012 trainval (16,551 images), validate in-domain on the VOC2007 test set (5K images) with 20 object categories. We then evaluate cross-domain generalization on three artistic targets: Comic (2,000 images; 6 categories), Watercolor (2,000 images; 6 categories), and Clipart (1,000 images; 20 categories).

\textbf{\textit{Cityscapes-C}} was designed to evaluates corruption robustness under a broad range of perturbations, including noise, blur, weather effects, and digital artifacts. Following common practice \cite{oadg,diffusion_dgod}, we use the Cityscapes \cite{cityscapes} train/val sets for in-domain training and validation (2,975/500 images). For out-of-domain evaluation, we report results on 15 corruption categories across 5 severity levels, yielding 75 corruption–severity combinations, each containing 500 images.

\begin{figure*}[ht]
  \centering
  \setlength{\tabcolsep}{1pt}
  \renewcommand{\arraystretch}{0}

  \begin{tabular}{@{} L{.02\textwidth} C{.3\textwidth} C{.3\textwidth} C{.3\textwidth}@{}}
    \RowThree{\rotatebox[origin=c]{90}{\footnotesize{Night Sunny}}}
      {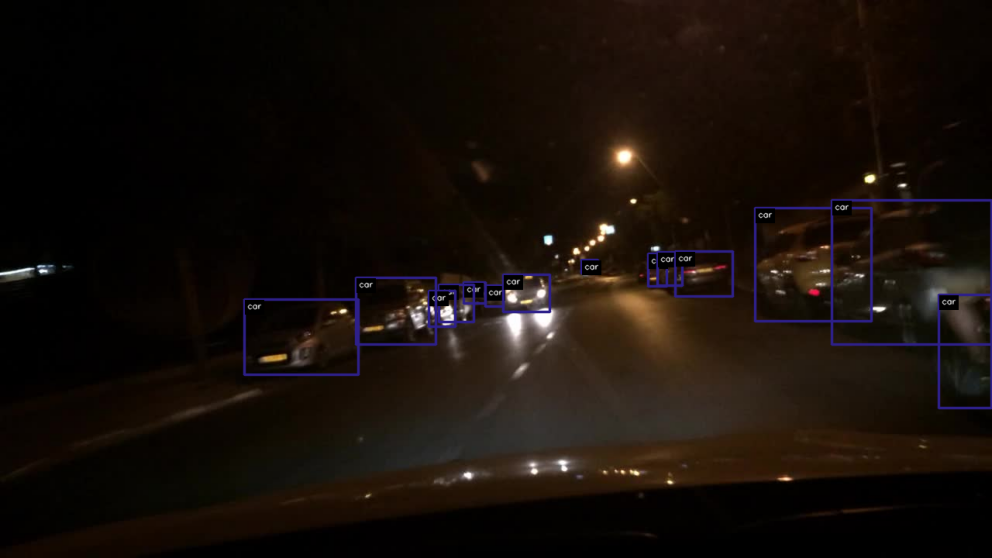}
      {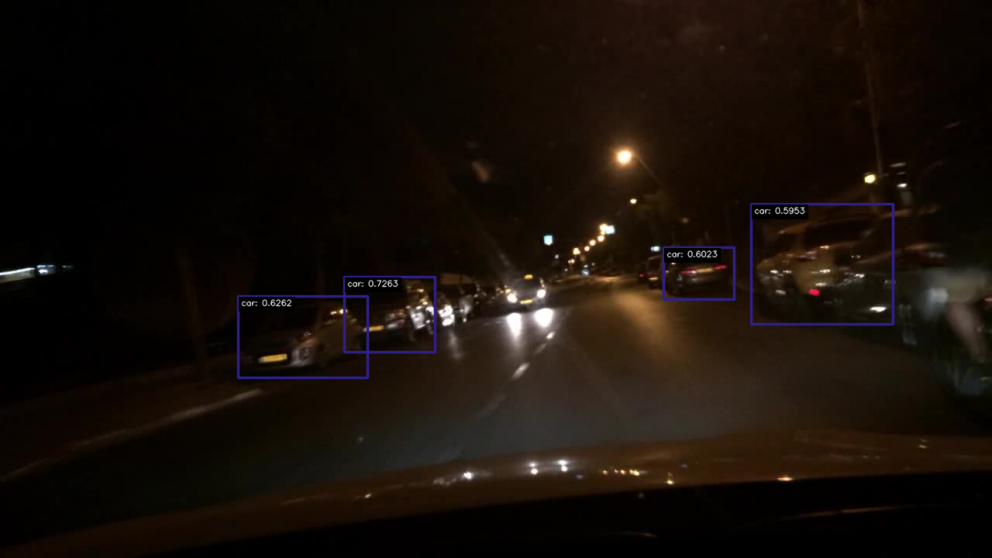}
      {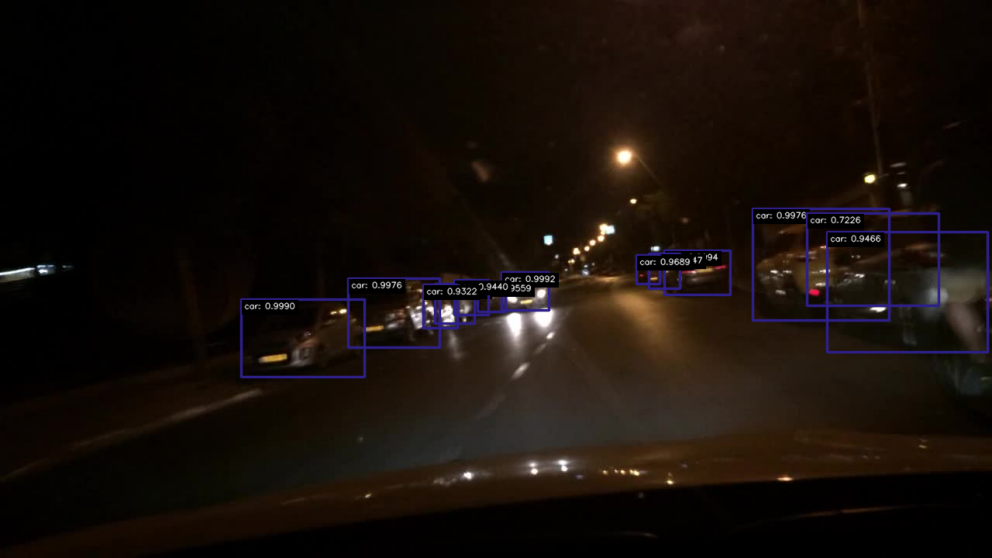}
    \RowThree{\rotatebox[origin=c]{90}{\footnotesize{Daytime Foggy}}}
      {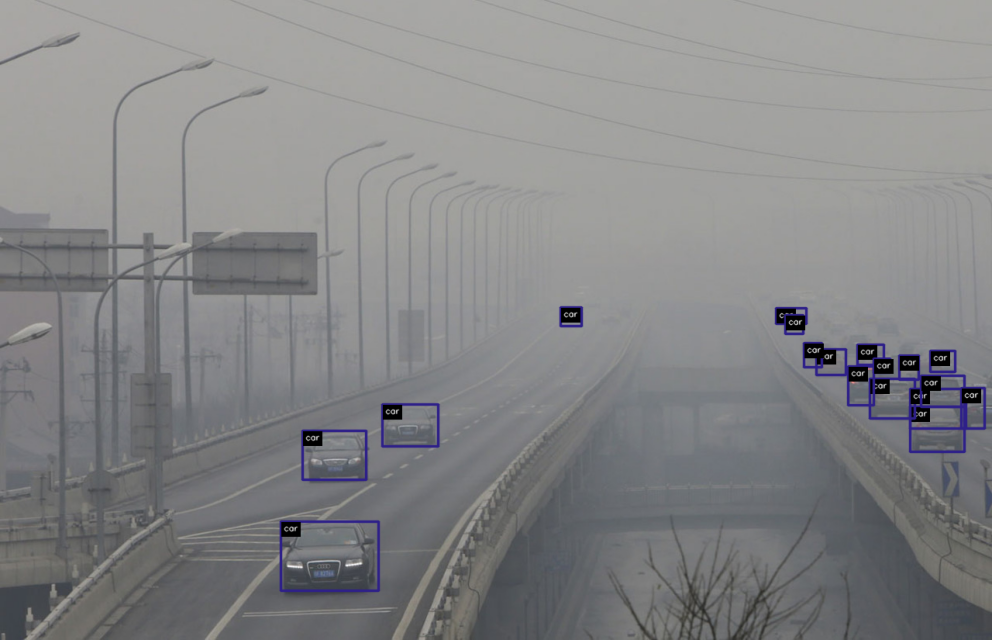}
      {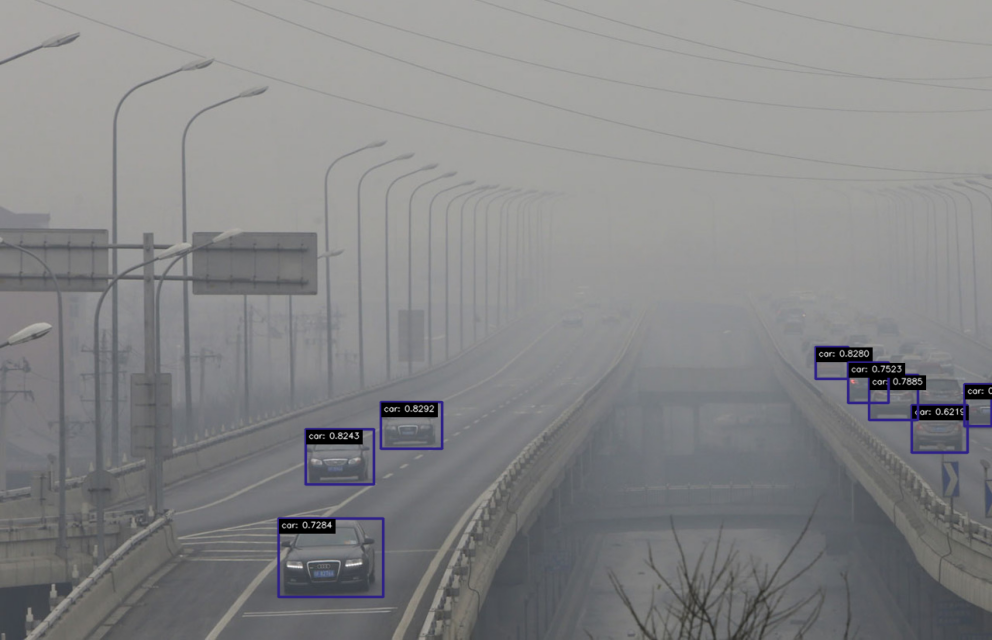}
      {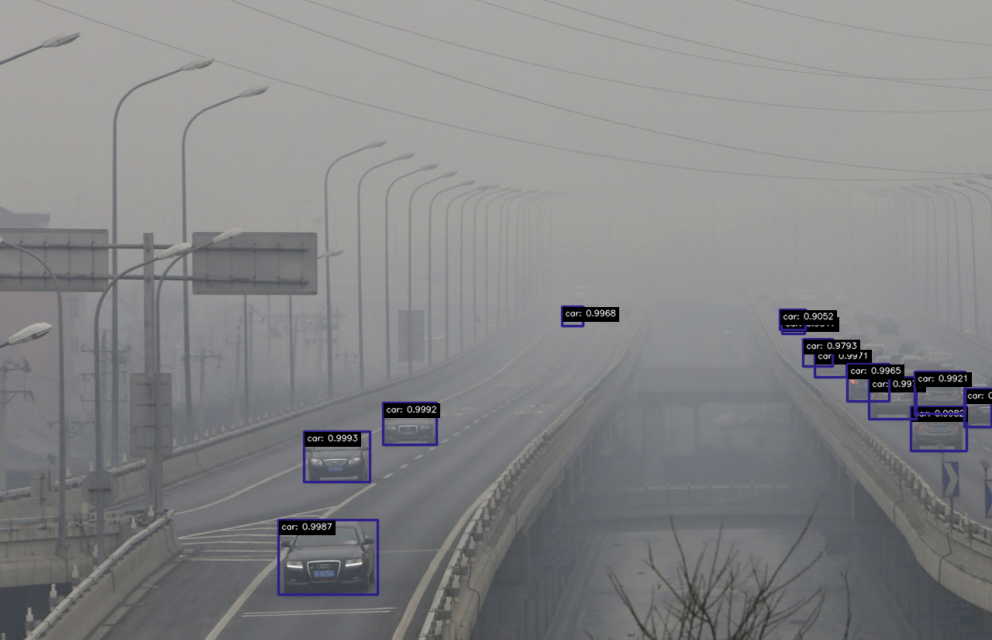}
  \RowThree{\rotatebox[origin=c]{90}{\footnotesize{Dusk Rainy}}}
      {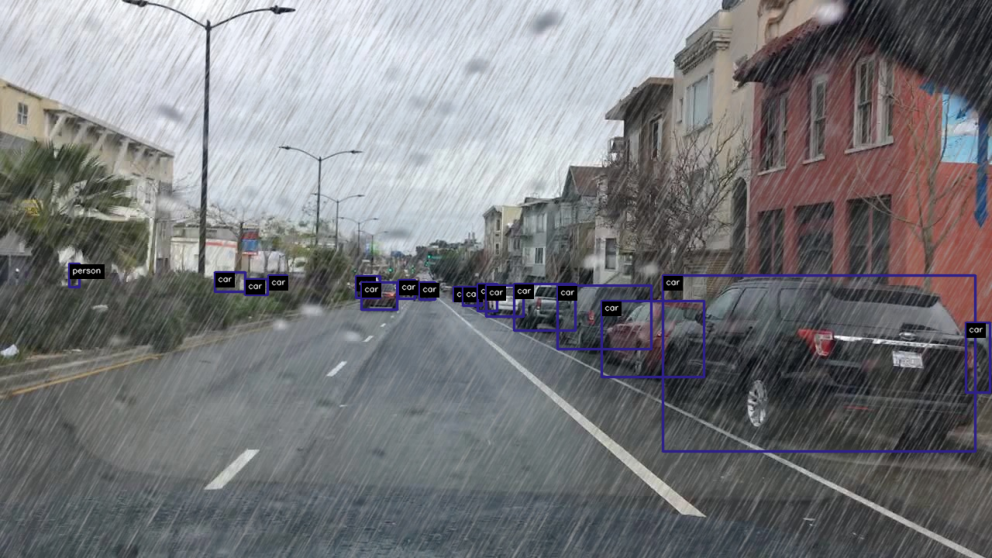}
      {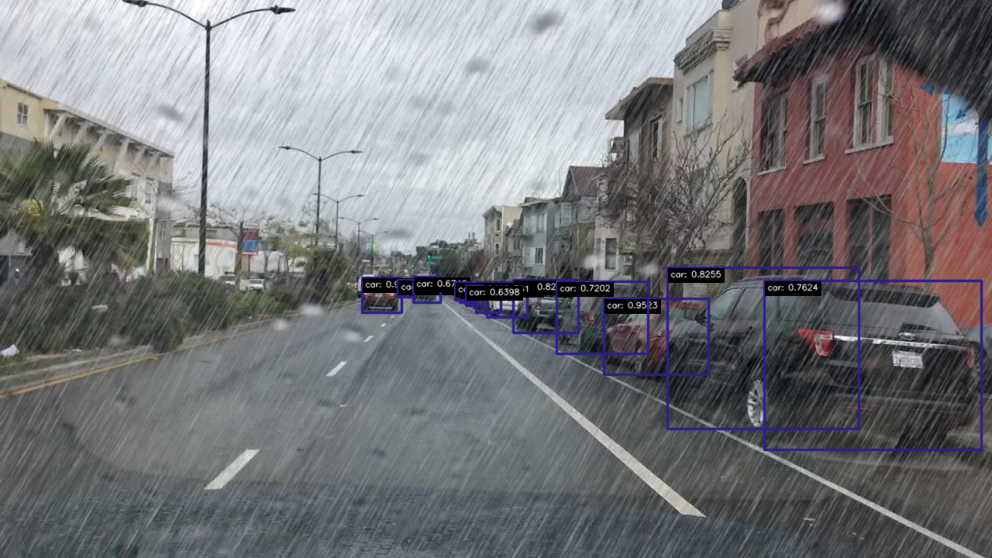}
      {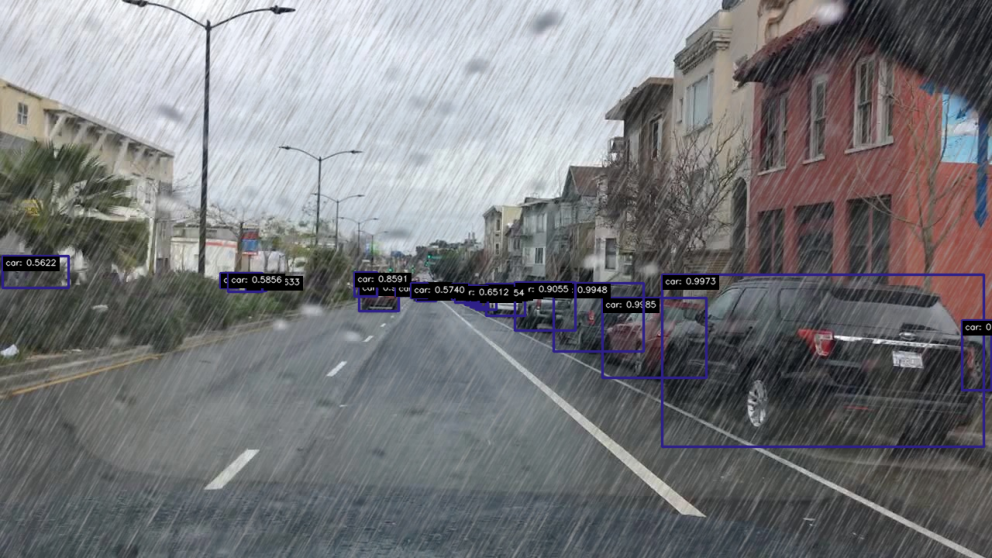}
  \end{tabular}

  \vspace{0pt}

  \begin{tabular}{@{} L{.05\textwidth} C{.3\textwidth} C{.3\textwidth} C{.3\textwidth} @{}}
     & \scriptsize{Ground Truth} & \scriptsize{PhysAug \cite{physaug_dgod}} & \scriptsize{\textbf{Ours.}} \\
  \end{tabular}

  \caption{Some qualitative results on Diverse Weather benchmark.}
  \label{fig:vis_qual}
\end{figure*}
\subsection{More details of implementation settings}
\textbf{\textit{Detailed implementation of our method.}}
All parameter ranges are fixed a priori and kept unchanged across datasets, detectors, and benchmark settings. For the primary augmentation controls, we set the maximum blur radius to $r_{\max}=6.0$, sample the sensor-noise scale $\alpha$ from the ISO-proxy range $[200,3200]$, and the blur budget $\kappa\in[0.6,\,3.0]$ \cite{poissian_gaussian,emva1288}. The label-safety factor is sampled as $\eta\in[0.10,0.20]$ and is applied only to very small objects with a box-area ratio below 0.01.
For DFSVD, the radial-prior exponent is sampled as $\gamma\in[0.18,0.70]$, while the spatial distance order is sampled as $p\in[1.7,3.0]$. The Gaussian random field uses a correlation length $\ell\in[30,110]$ which control the spatial smoothness of the locally varying defocus field. For the occlusion-aware refinement, we use $\delta=0.1$ and set $\sigma_{\mathrm{mask},i}=\delta\min(w_i,h_i)/3$. 
For the sensor-acquisition stage, the exposure gain is sampled as $g\in[0.82,1.20]$, and the read-noise level as $\sigma_r\in[1,8]$. Together with the ISO-proxy shot-noise scale $\alpha$, these settings follow established Poisson--Gaussian sensor-noise formulations and standardized camera characterization \cite{poissian_gaussian,emva1288}.  For the ISP stage, the tone-rendering exponent is sampled as $\gamma_{\mathrm{tm}}\in[2.1,2.4]$, covering the reference sRGB gamma of approximately 2.2, and the tone-mapping roll-off parameter is sampled as $\alpha_{\mathrm{tm}}\in[0.02,0.08]$. The per-channel white-balance gains are sampled as $\mathbf{w}\in[0.97,1.05]$, while color-correction matrix $\mathbf{M}$ is fixed to the identity matrix $\mathbf{M}=\mathbf{I}_3$ which preserves the input color channels based on conventional camera pipelines \cite{brooks2019unprocessing,srgb}. More generally, color perturbation can be introduced as $\mathbf{M}=\mathbf{I}3+\Delta\mathbf{M},\Delta M{ij}\sim\mathcal{U}(-\delta_c,\delta_c)$ followed by the diagonal correction $M{ii}\leftarrow M_{ii}+1-\sum_{j=1}^{3}M_{ij}$ which ensures that each row of $\mathbf{M}$ sums to one. In our experiments, we set $\delta_c=0$, and therefore use $\mathbf{M}=\mathbf{I}3$. These settings introduce controlled variation in the rendered appearance without dataset-specific calibration.

\textbf{\textit{Detailed experimental settings.}}
\begin{table}[ht]
    \centering
    \caption{Experimental settings.}
    \label{tab:experiment_setup}
    \small
    \setlength{\tabcolsep}{5pt}
    \renewcommand{\arraystretch}{1.05}
    \begin{tabularx}{0.8\columnwidth}{
        @{}
        >{\raggedright\arraybackslash}p{0.43\columnwidth}
        >{\raggedright\arraybackslash}X
        @{}
    }
        \toprule
        \textbf{Setting} & \textbf{Configuration} \\
        \midrule
        Optimizer             & SGD \\
        Learning rate         & $1\times10^{-3}$ \\
        Weight decay          & $1\times10^{-4}$ \\
        Batch size            & 8 \\
        Warmup iterations     & 500 \\
        Training iterations   & 20,000 \\
        Learning-rate decay   & [16,000, 19,000] \\
        Seed     & 42 \\
        Library  & MMDetection 3.3.0 \\
        \bottomrule
    \end{tabularx}
\end{table}
We follow the dataset splits, evaluation metrics, and detector configurations adopted by previous DGOD works to ensure consistent comparisons. All models are trained exclusively on the corresponding source-domain training set and evaluated directly on the unseen target domains without target-domain adaptation or fine-tuning.
Faster R-CNN is used as the primary detection framework. Following the standard configurations of the respective benchmarks, we employ a ResNet-101 backbone for DW and R2A and a ResNet-50 backbone for C2C. To evaluate whether the proposed augmentation remains effective with more recent pretrained visual representations, we additionally conduct experiments using DINOv2-Large, SAM-Huge, and DINOv3-Large backbones. We further evaluate the method with FCOS and YOLOv3 to examine its compatibility with different detector architectures.

The common optimization settings are reported in \cref{tab:experiment_setup}. Unless otherwise specified, all models are optimized using SGD for 20,000 iterations with a batch size of 8, an initial learning rate of $1\times10^{-3}$, and a weight decay of $1\times10^{-4}$. Linear warmup is applied during the first 500 iterations, and the learning rate is subsequently decayed at 16,000 and 19,000 iterations. All experiments are implemented using MMDetection 3.3.0 and conducted on a single NVIDIA H200 GPU with 140\,GB of memory. To ensure a fair and reproducible comparison, all evaluated detectors and competing methods are trained using the same random seed, fixed to 42. The remaining optimization settings are also kept unchanged across the compared methods within each benchmark, thereby reducing the influence of differences in the training protocol.

\section{More details of experiment results}
\label{sec:supp_classwise}

\subsection{Effect of exposure-conditioned coupling}

\begin{table}[ht]
\centering
\resizebox{\columnwidth}{!}{%
\begin{tabular}{ll ccccc cccc}
\toprule
& & \multicolumn{5}{c}{\textbf{DW benchmark}} & \multicolumn{4}{c}{\textbf{R2A benchmark}} \\
\cmidrule(lr){3-7}\cmidrule(lr){8-11}
\textbf{Stage} & \textbf{Method}
& \textbf{NS} & \textbf{DF} & \textbf{DR} & \textbf{NR} & \textbf{Avg.}
& \textbf{Cli.} & \textbf{Com.} & \textbf{Wat.} & \textbf{Avg.}\\
\midrule
\multirow{2}{*}{Optical}
& Spatially variant blur & 38.4 & 35.9 & 30.8 & 15.3 & 30.1 & 34.5 & 24.4 & 47.6 & 35.5 \\
& DFSVD (\textbf{Ours.}) & \textbf{42.9} & \textbf{39.1} & \textbf{42.2} & \textbf{26.2} & \textbf{37.6} & \textbf{43.4} & \textbf{34.5} & \textbf{55.1} & \textbf{44.3} \\
\midrule
\multirow{3}{*}{Sensor}
& Gaussian noise & 39.4 & 34.7 & 33.1 & 18.2 & 31.4 & 33.3 & 26.1 & 45.3 & 34.9 \\
& Poisson noise & 39.0 & 34.9 & 33.2 & 17.4 & 31.1 & 31.6 & 24.9 & 46.5 & 34.3 \\
& ECSN (\textbf{Ours.}) & \textbf{40.2} & \textbf{37.3} & \textbf{40.7} & \textbf{23.9} & \textbf{35.6} & \textbf{40.8} & \textbf{31.9} & \textbf{53.6} & \textbf{42.1} \\
\midrule
Camera aug.
& Rawgment \cite{yoshimura2023rawgment} & 42.5 & 37.6 & 38.9 & 20.1 & 34.8 & 33.0 & 25.2 & 45.7 & 34.6 \\
\midrule
\multirow{4}{*}{Composition}
& (DFSVD, GN) & 42.9 & 39.2 & 42.3 & 26.3 & 37.7 & 43.9 & 34.6 & 55.3 & 44.6 \\
& (DFSVD, PN) & 43.0 & 39.4 & 42.4 & 26.3 & 37.8 & 43.7 & 34.8 & 55.1 & 44.5 \\
& DFSVD + ind-PGN & 43.1 & 39.6 & 42.7 & 26.5 & 38.0 & 43.8 & 34.8 & 55.2 & 44.6 \\
& DFSVD--ECSN (\textbf{Ours.}) & \textbf{43.9} & \textbf{41.6} & \textbf{43.1} & \textbf{26.8} & \textbf{38.9} & \textbf{45.2} & \textbf{37.5} & \textbf{55.7} & \textbf{46.1} \\
\bottomrule
\end{tabular}
}
\caption{Matched controlling comparison.}
\label{tab:coupling_counterparts}
\end{table}

We couple DFSVD with Gaussian noise, denoted (DFSVD, GN), or with Poisson noise, denoted (DFSVD, PN), and build an uncoupled control, DFSVD+ind-PGN, that combines DFSVD with Poisson--Gaussian noise composed independently of the blurred exposure. 
The results are presented as in \cref{tab:coupling_counterparts}.
Because the three controls perform similarly while the exposure-conditioned coupling yields consistent additional gains, these results indicate that the improvement arises from coupling noise statistics to the post-defocus exposure, rather than merely from combining two augmentation mechanisms or from the choice of noise distribution.

We further replace each component with its conventional counterpart under the same protocol (Optical and Sensor groups in \cref{tab:coupling_counterparts}). DFSVD improves over spatially variant blur, and ECSN surpasses Gaussian/Poisson noise on DW and R2A. We also compare with Rawgment \cite{yoshimura2023rawgment}, a noise-accounted camera-based augmentation method. Our complete framework outperforms Rawgment, further supporting the effectiveness of the proposed acquisition-aware augmentation.

\subsection{Mechanism of improvements on artistic domains}
\label{sec:supp_artistic}
Although the proposed augmentation primarily models variations arising from camera acquisition, it yields substantial improvements on artistic domains such as Clipart and Comic in the Real-to-Artistic benchmark (\cref{table:voc}). As summarized in \cref{tab:dgod_augmentation}, existing S-DGOD methods diversify the source distribution without explicitly transforming real images into artistic styles. By varying texture, sharpness, and fine details while preserving object structure through the occlusion-aware refinement and GT-ALS, our method can reduce reliance on source-specific appearances and encourage transferable structural cues, thus improve generalization to artistic domains.
\subsection{Qualitative analysis} 
We present qualitative analyses for Diverse Weather benchmark. For each unseen domain, we randomly sample an image for visualization. \cref{fig:vis_qual} show the comparison between our method, the baseline, and the ground-truth annotations. Across these examples, our approach produces more complete and accurate detections, successfully localizing objects under challenging conditions such as adverse weather and severe illumination changes. Taken together, these qualitative results further support the effectiveness of the proposed cross-domain alignment strategy in improving detection generalization across diverse unseen target domains.

\subsection{Class-wise performance} 
Similar to the compared methods, we report the detailed average precision (AP) class-wise performance. 
In all tables of this section, bold denote the best results; '-' indicates the lack of a performance report; and $^\diamond$ indicates the results are obtained directly from referred works. Detailed class-wise results for classification-based methods on the Diverse Weather benchmark are available in \cite{single_dgod}, while those for domain adaptation methods on the Real-to-Artistic benchmark can be found in \cite{diffusion_dgod}. 
Finally, we omit the class-wise performance on the Corruptions benchmark, since no prior work has reported such results for this benchmark. Performance of our method is highlighted in \colorbox{blue!15}{light blue} in the tables. \cref{table:supp_dwd_nr,table:supp_dwd_dr,table:supp_dwd_df,table:supp_dwd_ns} present the average precision (AP) of object classes on the DW benchmark, and \cref{table:voc_clipart,table:voc_watercolor,table:voc_comic} present the AP of object classes on the R2A benchmark.

\begin{table*}[ht]
\centering
\caption{Class-wise performance of detection models on Night Rainy of Diverse Weather benchmark. $^\diamond$: results are obtained directly from \cite{diffusion_dgod,bridge}}
\label{table:supp_dwd_nr}
\resizebox{\linewidth}{!}{%
\begin{tabular}{|c|l|c|c|c|c|c|c|c|c|c|}
\hline
\textbf{Backbone} & \textbf{Methods}          & \textbf{Venue}           & \multicolumn{1}{l|}{\textbf{bus}} & \multicolumn{1}{l|}{\textbf{bike}} & \multicolumn{1}{l|}{\textbf{car}} & \multicolumn{1}{l|}{\textbf{motor}} & \multicolumn{1}{l|}{\textbf{person}} & \multicolumn{1}{l|}{\textbf{rider}} & \multicolumn{1}{l|}{\textbf{truck}} & \multicolumn{1}{l|}{\textbf{mAP50}} \\ \hline
\multirow{16}{*}{\textbf{\scriptsize{R101}}} &  $^\diamond$SDGOD \cite{single_dgod}    & CVPR'22                  & 24.4                              & 11.6                               & 29.5                              & 0.4                                 & 9.9                                  & 10.6                                & 17.6                                & 16.6                               \\ 
& $^\diamond$SRCD \cite{srcd}   & TNNLS'25                  & 26.5                              & 12.9                               & 32.4                              & 0.8                                 & 10.2                                 & 12.5                                & 24                                  & 17                                 \\ 
& $^\diamond$CLIP Gap \cite{clipthegap}   &CVPR'23                & 28.6                              & 12.1                               & 26.1                              & 9.2                                 & 12.3                                 & 9.6                                 & 22.9                                & 18.7                               \\
\hline

\end{tabular}
}
\end{table*}

\begin{table*}[t]
\centering
\caption{Class-wise performance of detection models on Dusk Rainy of Diverse Weather benchmark. $^\diamond$: results are obtained directly from \cite{diffusion_dgod,bridge}}
\label{table:supp_dwd_dr}
\resizebox{\linewidth}{!}{%
\begin{tabular}{|c|l|c|c|c|c|c|c|c|c|c|}
\hline
\textbf{Backbone}  & \textbf{Methods}   & \textbf{Venue}                  & \multicolumn{1}{l|}{\textbf{bus}} & \multicolumn{1}{l|}{\textbf{bike}} & \multicolumn{1}{l|}{\textbf{car}} & \multicolumn{1}{l|}{\textbf{motor}} & \multicolumn{1}{l|}{\textbf{person}} & \multicolumn{1}{l|}{\textbf{rider}} & \multicolumn{1}{l|}{\textbf{truck}} & \multicolumn{1}{l|}{\textbf{mAP50}} \\ \hline
\multirow{16}{*}{\textbf{\scriptsize{R101}}} & $^\diamond$SDGOD \cite{single_dgod} & CVPR'22                     & 37.1                              & 19.6                               & 50.9                              & 13.4                                & 19.7                                 & 16.3                                & 40.7                                & 28.2                               \\ 
& $^\diamond$SRCD \cite{srcd}   & TNNLS'25                  & 39.5                              & 21.4                               & 50.6                              & 11.9                                & 20.1                                 & 17.6                                & 40.5                                & 28.8                               \\ 
& $^\diamond$CLIP Gap \cite{clipthegap}   & CVPR'23               & 37.8                              & 22.8                               & 60.7                              & 16.8                                & 26.8                                 & 18.7                                & 42.4                                & 32.3                               \\
\hline

\end{tabular}
}
\end{table*}

\begin{table*}[t]
\centering
\caption{Class-wise performance of detection models on Night Sunny of Diverse Weather benchmark. $^\diamond$: results are obtained directly from \cite{diffusion_dgod,bridge}}
\label{table:supp_dwd_ns}
\resizebox{\linewidth}{!}{%
\begin{tabular}{|c|l|c|c|c|c|c|c|c|c|c|}
\hline
\textbf{Backbone} & \textbf{Methods}   & \textbf{Venue}                  & \multicolumn{1}{l|}{\textbf{bus}} & \multicolumn{1}{l|}{\textbf{bike}} & \multicolumn{1}{l|}{\textbf{car}} & \multicolumn{1}{l|}{\textbf{motor}} & \multicolumn{1}{l|}{\textbf{person}} & \multicolumn{1}{l|}{\textbf{rider}} & \multicolumn{1}{l|}{\textbf{truck}} & \multicolumn{1}{l|}{\textbf{mAP50}} \\ 
\multirow{16}{*}{\textbf{\scriptsize{R101}}} & $^\diamond$SDGOD \cite{single_dgod}  & CVPR'22                    & 40.6          & 35.1          & 50.7          & 19.7           & 34.7            & 32.1           & 43.4           & 36.6          \\ 
& $^\diamond$SRCD \cite{srcd}   & TNNLS'25                 & 43.1          & 32.5          & 52.3          & 20.1           & 34.8            & 31.5           & 42.9           & 36.7          \\ 
& $^\diamond$CLIP Gap \cite{clipthegap}  & CVPR'23               & 37.7          & 34.3          & 58            & 19.2           & 37.6            & 28.5           & 42.9           & 36.9          \\ 
& $^\diamond$PDOC \cite{pdod}  & CVPR'24                   & 40.9          & 35            & 59            & 21.3           & 40.4            & 29.9           & 42.9           & 38.5          \\ 
& $^\diamond$OA-Mix \cite{oadg}  & AAAI'24                   & -             & -             & -             & -              & -               & -              & -              & 38.6          \\ 
& $^\diamond$OADG \cite{oadg}     & AAAI'24                 & -             & -             & -             & -              & -               & -              & -              & 38            \\
\hline

\end{tabular}
}
\end{table*}

\begin{table*}[t]
\centering
\caption{Class-wise performance of detection models on Daytime Foggy of Diverse Weather benchmark. $^\diamond$: results are obtained directly from \cite{diffusion_dgod,bridge}.}
\label{table:supp_dwd_df}
\resizebox{\linewidth}{!}{%
\begin{tabular}{|c|l|c|c|c|c|c|c|c|c|c|}
\hline
\textbf{Backbone} & \textbf{Methods}     & \textbf{Venue}                & \multicolumn{1}{l|}{\textbf{bus}} & \multicolumn{1}{l|}{\textbf{bike}} & \multicolumn{1}{l|}{\textbf{car}} & \multicolumn{1}{l|}{\textbf{motor}} & \multicolumn{1}{l|}{\textbf{person}} & \multicolumn{1}{l|}{\textbf{rider}} & \multicolumn{1}{l|}{\textbf{truck}} & \multicolumn{1}{l|}{\textbf{mAP50}} \\ \hline
\multirow{16}{*}{\textbf{\scriptsize{R101}}} & $^\diamond$SDGOD \cite{single_dgod}   & CVPR'22                   & 32.9                              & 28                                 & 48.8                              & 29.8                                & 32.5                                 & 38.2                                & 24.1                                & 33.5                               \\ 
& $^\diamond$SRCD \cite{srcd} & TNNLS'25                    & 36.4                              & 30.1                               & 52.4                              & 31.3                                & 33.4                                 & 40.1                                & 27.7                                & 35.9                               \\ 
& $^\diamond$CLIP Gap \cite{clipthegap}   & CVPR'23                & 36.1                              & 34.3                               & 58                                & 33.1                                & 39                                   & 43.9                                & 25.1                                & 38.5                               \\
\hline

\end{tabular}
}
\end{table*}

\begin{table*}[t]
  \centering
 \caption{Class-wise performance of detection methods on Clipart of Real to Artistic benchmark. $^\triangleright$: results are obtained directly from \cite{ddt_iccv2025,bridge}.}
\label{table:voc_clipart}
 \resizebox{\textwidth}{!}{%
\begin{tabular}{|c|l|c|c|c|c|c|c|c|c|c|c|c|c|c|c|c|c|c|c|c|c|c|c|}
\hline
\textbf{Backbone} & \textbf{Methods}  & \textbf{Venue}              & \textbf{aero.} & \textbf{bike} & \textbf{bird} & \textbf{boat} & \textbf{bottle} & \textbf{bus}  & \textbf{car}  & \textbf{cat}  & \textbf{chair} & \textbf{cow}  & \textbf{table} & \textbf{dog}  & \textbf{horse} & \textbf{motor.} & \textbf{psn.} & \textbf{plant.} & \textbf{sheep} & \textbf{sofar} & \textbf{train} & \textbf{tv}   & \textbf{mAP50}  \\ \hline
\multirow{7}{*}{\textbf{\scriptsize{R101}}} & $^\triangleright$Div \cite{divalign}  & CVPR'24                 & 29.3           & 50.3          & 23.4          & 35.3          & 45.3            & 49.8          & 33.4          & 10.6          & 43.3           & 22.3          & 31.6           & 4.5           & 32.9           & 51.9          & 40.2          & 51.1            & 18.2           & 29.6           & 42.3           & 28.5          & 33.7          \\ 
& $^\triangleright$DivAlign \cite{divalign} & CVPR'24             & 34.4           & 64.4 & 22.7          & 27            & 45.6            & 59.2          & 32.9          & 7             & 46.8           & 55.8 & 28.9           & 14.5          & 44.4  & 58            & 55.2          & 52.1            & 14.8           & 38.4  & 42.5           & 33.9          & 38.9          \\
\hline
\end{tabular}
 }
\end{table*}

\begin{table*}[t]
    \centering
 \caption{Class-wise performance of detection methods on Comic of Real to Artistic benchmark. $^\triangleright$: results are obtained directly from \cite{ddt_iccv2025,bridge}.}
\label{table:voc_comic}
 \resizebox{0.87\linewidth}{!}{%
\begin{tabular}{|c|l|c|c|c|c|c|c|c|c|}
\hline
\textbf{Backbone} & \multicolumn{1}{|c|}{\textbf{Methods}} & \textbf{Venue} & \textbf{Bike} & \textbf{Bird} & \textbf{Car}  & \textbf{Cat} & \textbf{Dog}  & \textbf{Person} & \textbf{mAP50}  \\ \hline
\multirow{7}{*}{\textbf{\scriptsize{R101}}} & $^\triangleright$Div \cite{divalign}  & CVPR'24                     & 41.7          & 12.3          & 29            & 13.2         & 20.6          & 36.5            & 25.5          \\ 
& $^\triangleright$DivAlign \cite{divalign}  & CVPR'24                  & 54.1 & 16.9          & 30.1          & 25  & 27.4 & 45.9            & 33.2          \\ 
& PhysAug \cite{physaug_dgod}    & AAAI'25                 & 37.4          & 11            & 31.7          & 12.4         & 15.9          & 28.7            & 22.9         \\ 
& $^\triangleright$GDD \textit{\scriptsize{(Diff. Guided)}} \cite{diffusion_dgod}& CVPR'25       & 47.6          & 21            & 35.3          & 9.1          & 21.6          & 43.5            & 29.7          \\ 
& $^\triangleright$Boost \cite{ddt_iccv2025} & ICCV'25      & 48.7          & 16.9          & 39.0          & 8.9          & 20.1          & 46.6            & 30.0          \\ 
& $^\triangleright$Bridge \cite{bridge} & CVPR'26      & -          & -          & -          & -          & -          & -             & 32.9          \\
\hline
\end{tabular}
 }
\end{table*}

\begin{table*}[t]
    \centering
 \caption{Class-wise performance of detection methods on Watercolor Real to Artistic benchmark. $^\triangleright$: results are obtained directly from \cite{ddt_iccv2025,bridge}.}
\label{table:voc_watercolor}
 \resizebox{0.87\linewidth}{!}{%
\begin{tabular}{|c|l|c|c|c|c|c|c|c|c|}
\hline
\textbf{Backbone} & \multicolumn{1}{|c|}{\textbf{Methods}} & \textbf{Venue} & \textbf{Bike} & \textbf{Bird} & \textbf{Car}  & \textbf{Cat} & \textbf{Dog}  & \textbf{Person} & \textbf{mAP50}  \\ \hline
\multirow{7}{*}{\textbf{\scriptsize{R101}}} & $^\triangleright$Div \cite{divalign} & CVPR'24                 & 87.1          & 51.7          & 53.6          & 35.1          & 23.6          & 63.6            & 52.5          \\ 
& $^\triangleright$DivAlign \cite{divalign}  & CVPR'24            & 90.4 & 51.8          & 51.9          & 43.9 & 35.9          & 70.2            & \textbf{57.5} \\ 
& PhysAug \cite{physaug_dgod} & AAAI'25              & 73.4          & 47.6          & 56.8          & 25            & 26.7          & 55.8            & 47.6            \\ 
& $^\triangleright$GDD \textit{\scriptsize{(Diff. Guided)}} \cite{diffusion_dgod} & CVPR'25 & 90.1          & 51            & 48.5          & 40.2          & 28.9          & 66.7            & 54.2          \\ 
& $^\triangleright$Boost \cite{ddt_iccv2025} & ICCV'25 & 83.9          & 53.0          & 54.0          & 42.5          & 36.3          & 69.6            & 56.6          \\ 
& $^\triangleright$Bridge \cite{bridge} & CVPR'26 &  -          & -          & -          & -          & -          & -              & 56.1          \\
\hline
\end{tabular}
 }
\end{table*}

\end{document}